\documentclass[lettersize,journal]{IEEEtran}
\usepackage[T1]{fontenc}
\usepackage{amsmath,amsfonts,amssymb}
\usepackage{array}
\usepackage{booktabs}
\usepackage{multirow}
\usepackage{makecell}
\usepackage[caption=false,font=footnotesize,labelfont=sf,textfont=sf]{subfig}
\usepackage{textcomp}
\usepackage{stfloats}
\usepackage{url}
\usepackage{graphicx}
\usepackage{cite}
\usepackage{xcolor}
\newcommand{\R}{\mathbf R}
\newcommand{\tvec}{\mathbf t}
\newcommand{\Lvec}{\mathbf L}
\newcommand{\x}{\mathbf x}
\newcommand{\Lc}{\mathcal L}
\newcommand{\Ltd}{\mathcal L_{\mathrm{3D}}}
\newcommand{\Lsil}{\mathcal L_{\mathrm{sil}}}
\newcommand{\Ledge}{\mathcal L_{\mathrm{edge}}}
\newcommand{\wedg}{w_{\mathrm{edge}}}
\newcommand{\mm}{\,mm}
\newcommand{\dg}{^\circ}
\newcommand{\ra}{$\rightarrow$}
\newcommand{\figref}[1]{Fig.~\ref{#1}}
\newcommand{\tabref}[1]{Table~\ref{#1}}
\newcommand{\secref}[1]{Section~\ref{#1}}
\newcommand{\dset}[1]{\texttt{#1}}

\begin{document}

\title{One Parametric CAD for a Whole Part Family: Training-Free Joint 6D Pose and Continuous Dimension Estimation from RGB-D for Industrial Sorting and Depalletizing}

\author{Jinpeng~Han, Jincheng~Han, Yue~Cao, Guanqiu~Guo, Haojia~Gao, Zhuo~Zou, Bokui~Chen, and Xueqian~Wang%
\thanks{Jinpeng Han, Guanqiu Guo, and Haojia Gao are with the Tsinghua Shenzhen International Graduate School, Tsinghua University, Shenzhen 518055, China, and also with Everwise-Tech Co., Ltd., Shenzhen, China (e-mail: hjp26@mails.tsinghua.edu.cn).}%
\thanks{Bokui Chen and Xueqian Wang are with the Tsinghua Shenzhen International Graduate School, Tsinghua University, Shenzhen 518055, China (e-mail: wang.xq@sz.tsinghua.edu.cn).}%
\thanks{Yue Cao is with Fudan University, Shanghai 200433, China, and also with Everwise-Tech Co., Ltd., Shenzhen, China.}%
\thanks{Zhuo Zou is with Fudan University, Shanghai 200433, China.}%
\thanks{Jincheng Han is with Northeast Normal University, Changchun 130024, China.}%
\thanks{Corresponding author: Xueqian Wang.}}

\markboth{Preprint}%
{Han \MakeLowercase{\textit{et al.}}: One Parametric CAD for a Whole Part Family}

\maketitle

\begin{abstract}
Many industrial objects form \emph{part families} that share one topology and differ only in a few dimensions, such as bolts of different lengths or cartons of continuously varying size. CAD-based 6D pose estimators require one CAD model per specification, so their cost grows with the number of specifications $N$, and cannot handle continuous sizes. We present a training-free method that fits a single parametric CAD model to one RGB-D image and an instance mask, jointly estimating the 6D pose and continuous dimensions. Depth-to-SDF, silhouette, and RGB edge residuals are robustified with a Geman--McClure kernel and minimized by Levenberg--Marquardt at a cost independent of $N$. A ground-truth-free completeness check rejects dimensions left under-determined by occlusion. On simulated piles of M10 bolts with ten lengths, length classification reaches 96.4\% for bolts with both ends visible and 98.4\% after the check, with a 0.50\mm{} median position error; at $N=10$ the method is 6.8 times faster than fitting one CAD per specification and outperforms FoundationPose and SAM-6D. On simulated cartons, accepted boxes have an 8.6\mm{} median corner error. On real robots, 89.0\% of 200 bolt-sorting cycles succeed end to end, and 99 of 100 real cartons were picked at a public logistics exhibition.

\textbf{\textit{Note to Practitioners}}---This work addresses a common but overlooked problem in factories and logistics: the objects to be picked belong to one family that has the same shape but different sizes. Examples are a bin with a dozen lengths of the same bolt type, or a pallet of cartons whose length, width, and height differ and are not known in advance. Conventional vision software needs one CAD model per specification and matches them one by one, which becomes slower as specifications are added, and it cannot model cartons of continuously varying size. Deep-learning methods need large annotated datasets and must be retrained for new specifications. Our method needs only one CAD model and a few lines of configuration stating which segment can stretch (e.g., the bolt shank) or which axes can scale (e.g., a carton). It then returns the position, orientation, and actual dimensions of each object in a single computation whose time does not grow with the number of specifications; no training and no large foundation-model features are needed. For objects whose ends are hidden, the system decides automatically whether the size can be trusted and defers untrusted objects to the next frame, which avoids sorting errors. For both bolts and cartons the full pose and size of every object are required to infer which object lies on top of which, and hence which one can be picked safely. In two real systems, bolt sorting achieved 89.0\% one-shot end-to-end success, with almost all failures caused by the gripper touching neighboring bolts, and carton picking succeeded 99 times out of 100 at a public exhibition. The method runs on consumer laptop GPUs, and perception takes only a fraction of the robot cycle. Users only need to provide a CAD model and its annotation to transfer the method to other families such as nuts, profiles, or totes. Current limitations are that errors occur when the segmentation network merges two similar adjacent objects into one mask, and that perception speed has not yet been optimized for production cycle times.
\end{abstract}


\section{Introduction}
\IEEEPARstart{R}{obotic} bin picking and depalletizing are among the most common and most vision-dependent operations in manufacturing and logistics automation~\cite{kleeberger2020survey,zeng2022pprnet,arpenti2020depal,kim2024depal}. In these tasks, the robot must accurately estimate the 6D pose of a target in cluttered or tightly stacked scenes so that the gripper or suction cup makes reliable contact~\cite{mahler2017dexnet,valero2025depal}. CAD-based pose estimation of novel objects has advanced rapidly: FoundPose~\cite{ornek2024foundpose}, FoundationPose~\cite{wen2024foundationpose}, MegaPose~\cite{labbe2022megapose}, GigaPose~\cite{nguyen2024gigapose}, and SAM-6D~\cite{lin2024sam6d} handle new objects given only their CAD models, without fine-tuning, and perform well on the BOP benchmark~\cite{nguyen2025bop}.

However, industrial objects are rarely a collection of unrelated shapes. Most of them form \emph{part families}: they share the same topology and differ only in a few key dimensions. By the way their geometry varies, they fall into two groups. \emph{Locally (piecewise) stretched families}, such as hex or socket bolts of one head type but different lengths, pins, guide rails, and cut-to-length aluminum profiles, keep their functional ends and cross-section and differ only in the length of one constant-section segment; they usually come in dozens of standard specifications. \emph{Globally anisotropically scaled families}, such as shipping cartons, totes, and packaging boxes, are all cuboids whose length, width, and height vary continuously, so no finite catalogue exists. Nuts, washers, and bearings are similar parametric families.

Existing methods face a dilemma with such objects. CAD-based methods require one CAD per specification. For discrete multi-specification objects such as bolts, pose estimation must be run for every CAD and the scores compared, so the cost grows linearly with the number of specifications $N$. More importantly, as shown in \secref{sec:bolts}, neither the FoundationPose score nor the DINOv2-based~\cite{oquab2024dinov2} template matching of SAM-6D can be compared reliably across CADs: after cropping and resizing to 224\,px the absolute scale is lost, and bolts of adjacent lengths become almost indistinguishable. For cartons of continuous size, fixed-CAD methods do not apply at all. Category-level pose and size estimators~\cite{wang2019nocs,tian2020spd} do output sizes, but they require extensive training on the target category, and their accuracy rarely supports millimeter-level physical grasping. The recent CALIPER~\cite{gupta2026caliper} points out that the crop-and-resize step of common recognition pipelines erases physical scale and shows that metric size evidence improves the recognition of look-alike screws; however, it outputs only a class label, does not estimate 6D pose, and requires a trained recognition network plus RGB-D enrollment data for every class.

\begin{figure*}[!t]
\centering
\includegraphics[width=0.82\textwidth]{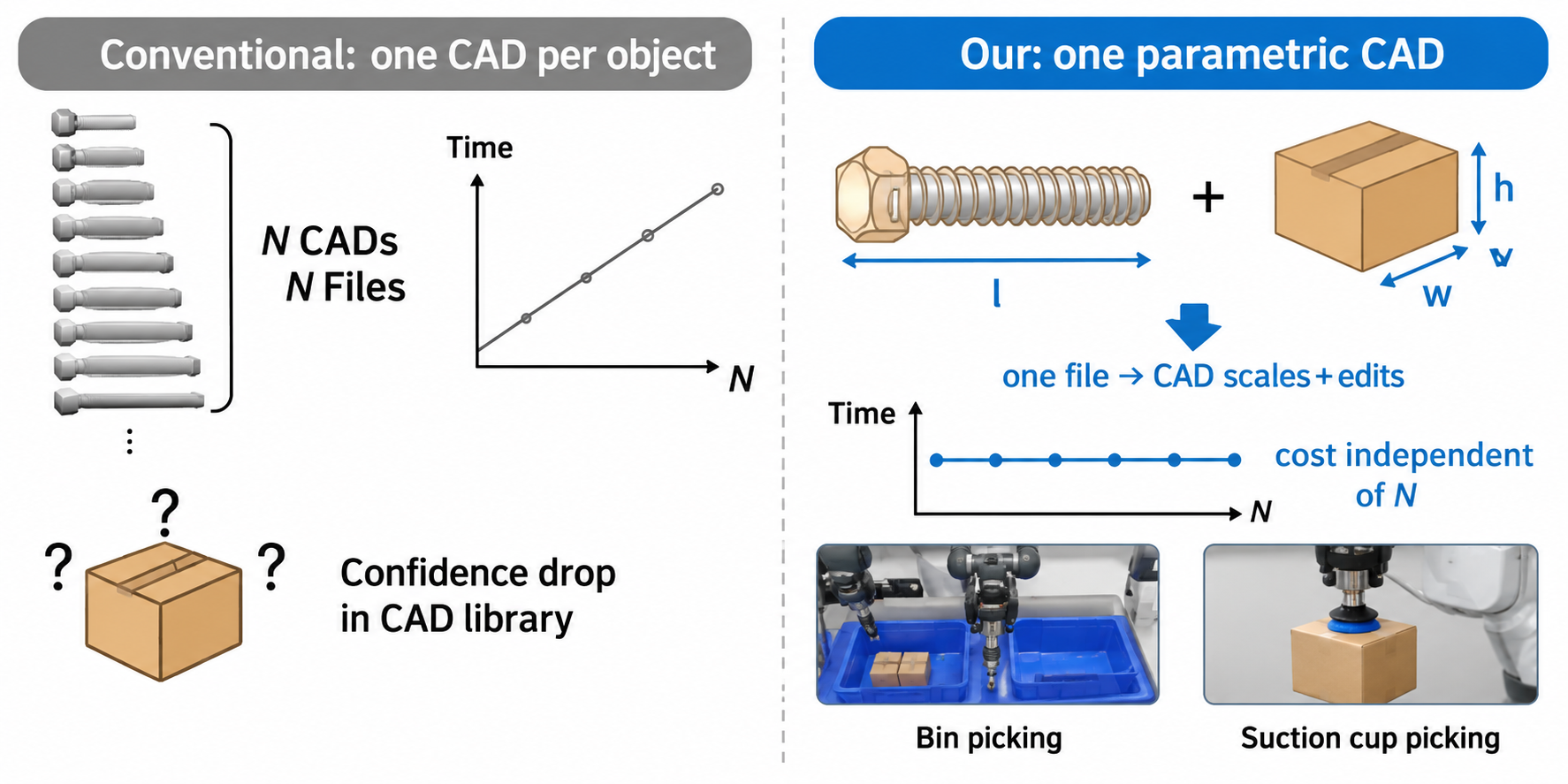}
\caption{Concept of the proposed method. Left: conventional model-based pipelines need one CAD per specification and run $N$ times (cost grows with $N$), and cannot handle continuously varying sizes. Right: a single parametric CAD (stretchable shank for bolts, three scalable axes for boxes) is fitted once to recover the 6D pose and continuous dimensions jointly.}
\label{fig:concept}
\end{figure*}

\begin{figure*}[!t]
\centering
\includegraphics[width=\textwidth]{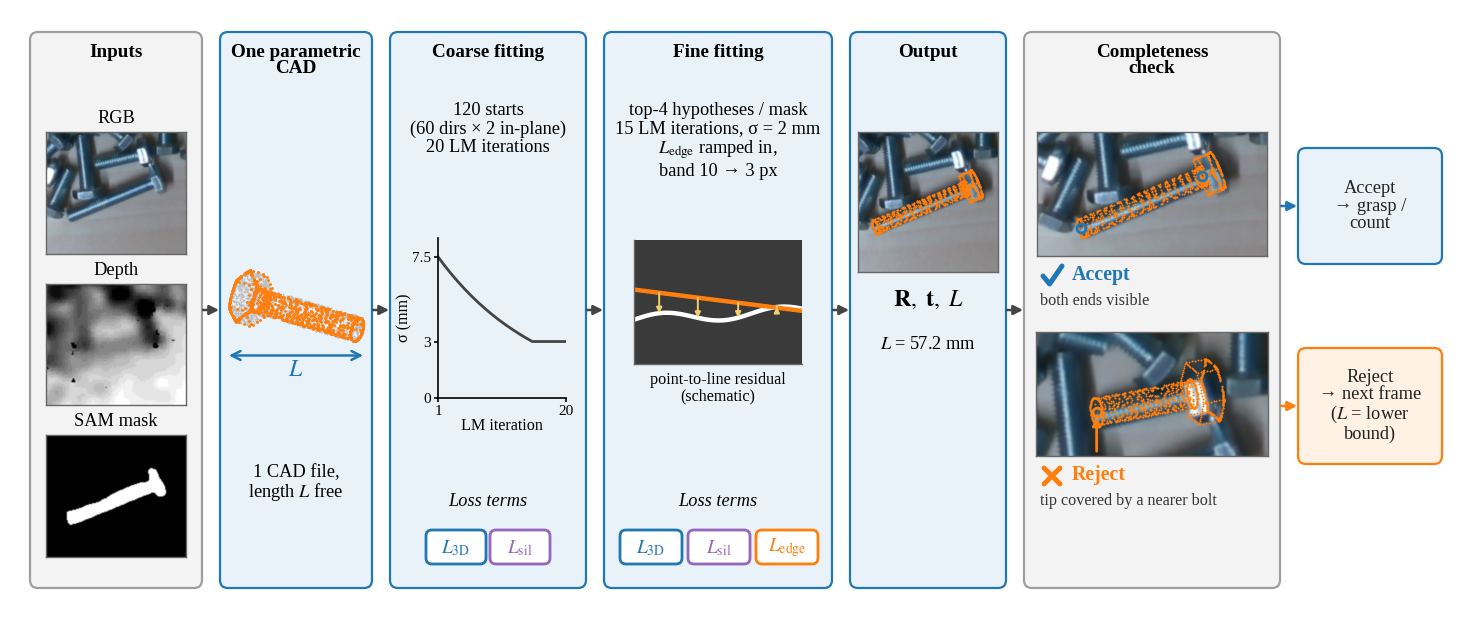}
\caption{Overview of the pipeline. A text-prompted SAM mask, the aligned depth, and the RGB image are fed to a coarse multi-start fitting (depth + silhouette, annealed $\sigma$), followed by fine fitting with the RGB edge term on the top-4 distinct hypotheses. The completeness check accepts a dimension only if both ends are observed; rejected instances are deferred to the next frame.}
\label{fig:pipeline}
\end{figure*}

Our idea is simple: since the members of a part family differ only in a few dimensions, we treat these dimensions as continuous parameters and optimize them together with the pose (\figref{fig:concept}). We use a single CAD file and state in a configuration which segment may stretch or which axes may scale. Model points, model edges, and the signed distance field (SDF) are written as differentiable functions of the dimensions, and depth, silhouette, and RGB edge observations jointly constrain $6+K$ parameters ($K=1$ for the bolt length, $K=3$ for the carton dimensions), which are solved by Levenberg--Marquardt (LM) in a single run. One fit thus performs localization, measurement, and specification identification at once, at a cost independent of $N$. The pipeline is shown in \figref{fig:pipeline}.

The main contributions of this paper are as follows.
\begin{itemize}
\item \textbf{Joint pose--dimension estimation with a single parametric CAD.} One CAD and a few lines of annotation suffice to handle both piecewise-stretched (bolts, $K=1$) and three-axis-scaled (cartons, $K=3$) part families. The method is training-free, uses no foundation-model features such as DINOv2, and covers all specifications in one fit. At $N=10$ it takes about 1/6.8 of the time of fitting one CAD per specification, with comparable classification accuracy.
\item \textbf{A ground-truth-free completeness check.} Occlusion makes some dimensions observable only as lower bounds. The check verifies that both ends of every dimension are observed and rejects almost all ``long estimated as short'' errors: in simulation it raises bolt classification accuracy from 79.3\% to 98.4\%, and on real bolts the misclassification lower bound from a count test is 0.97\%.
\item \textbf{Systematic evaluation and two closed-loop robot systems.} We compare with FoundationPose, SAM-6D, and one-CAD-per-specification fitting under a common protocol on simulated and real data, and ablate the RGB edge term on both object types. We report 200 closed-loop sorting cycles on dense real bolt piles (89.0\% end-to-end success) and 100 picks of real, filled logistics cartons with a 40\,cm suction gripper at a public industrial logistics exhibition (99 successes).
\item \textbf{Datasets and code.} We will release four datasets (2851 frames in total: \dset{bolt\_sim} 65, \dset{bolt\_real} 100, \dset{box\_sim} 2000, \dset{box\_real} 686), the pose and size annotations generated by our method and reviewed manually, and code that reproduces every number in this paper. The annotations can serve as training data for learning-based methods.
\end{itemize}

The rest of the paper is organized as follows. \secref{sec:related} reviews related work. \secref{sec:problem} defines the problem and the parametric CAD model. \secref{sec:method} presents the loss, the optimization, and the completeness check. \secref{sec:setup} describes the datasets, metrics, and setup. Sections~\ref{sec:bolts} and~\ref{sec:boxes} report results on bolts and cartons, including the closed-loop systems. \secref{sec:discussion} discusses limitations, and \secref{sec:conclusion} concludes the paper.

\section{Related Work}\label{sec:related}

\subsection{CAD-Based Pose Estimation of Novel Objects}
Methods represented by MegaPose~\cite{labbe2022megapose}, FoundationPose~\cite{wen2024foundationpose}, GigaPose~\cite{nguyen2024gigapose}, SAM-6D~\cite{lin2024sam6d}, and FoundPose~\cite{ornek2024foundpose} are trained on large-scale synthetic data and can be applied to a new object once its CAD is given. They usually generate pose hypotheses and then select the best one with a learned scoring network or by feature matching. They assume a one-to-one correspondence between CAD and object: when several CADs differ only in size, the scoring network is designed to rank hypotheses of the same CAD and cannot reliably compare different CADs, and the instance matching of SAM-6D relies on DINOv2 features of 224\,px crops, which discard absolute scale.

AlignPose~\cite{mikestikova2026alignpose} refines poses by multi-view feature-metric alignment: at the coarse pose it renders the CAD once per view, extracts DINOv2 features, registers them as 3D feature points, projects these points into every view, compares them with the query features, and optimizes a robustly weighted objective with LM. Our optimization has a similar form (3D model points projected into the image, robust residuals, and LM), and this framework itself is not our contribution. The differences are threefold. 1)~\emph{Specification identification}: the initial candidates of AlignPose come from a single-view estimator run once per CAD, so identifying the specification among $N$ candidates still scales with $N$; our variables include continuous dimensions, and one CAD covers the whole family. 2)~\emph{Residual type}: AlignPose compares DINOv2 features extracted from images cropped and resized to a fixed size, which, for the same reason that SAM-6D cannot separate adjacent lengths (\secref{sec:compare}), are insensitive to absolute scale; we use geometric quantities (SDF distance, silhouette distance transform, and point-to-line edge distance) and no foundation-model features. 3)~\emph{Input}: AlignPose needs several calibrated RGB cameras, whereas we use one RGB-D camera whose depth provides the scale constraint that makes the dimensions identifiable. Because the input modalities differ, we do not compare with AlignPose numerically.

\subsection{Geometry- and Edge-Driven Pose Refinement and Tracking}
ICP~\cite{besl1992icp} and point pair features~\cite{drost2010ppf} are standard geometric registration methods in industry. ICG~\cite{stoiber2022icg} fuses region (silhouette) and depth correspondences for efficient tracking of textureless objects, and edge- or contour-based methods~\cite{zhang2019edge} are widely used for textureless industrial parts. All of them assume a rigid CAD of known size; when the size is unknown, the size error is transferred to the pose. We borrow their residual designs (depth correspondence, silhouette, and edges) but include the dimensions as differentiable parameters in the same optimization, and we explicitly handle dimensions that are under-determined because of occlusion with the completeness check.

\subsection{Category-Level Pose and Size Estimation and Size-Based Part Recognition}
NOCS~\cite{wang2019nocs} and its successors~\cite{tian2020spd} estimate pose and size at the category level, but they depend on category training data, usually target household objects, and reach centimeter-level accuracy. CALIPER~\cite{gupta2026caliper} shows that scale is essential to distinguish look-alike industrial screws: it fuses metric size evidence with YOLOv8n-seg detection and frozen DINOv2 features and clearly improves the recognition of such screws. However, it outputs only a class, does not estimate 6D pose, requires training an embedding network and RGB-D enrollment data for every class, and its robot-arm experiment performs recognition only, without grasping or sorting. Our method outputs both the 6D pose and continuous dimensions, needs no enrollment of specifications, and works in dense 3D piles of about 64 bolts per image.

\subsection{Vision-Guided Robotic Depalletizing and Bin Picking}
Depalletizing systems typically rely on prior knowledge of the pallet content~\cite{arpenti2020depal}, or first detect boxes with a learned detector and then estimate their position, orientation, and size from depth~\cite{kim2024depal,valero2025depal}. For real logistics cartons of unknown size that are tightly stacked and printed, depth alone hardly delineates the boundaries between boxes, while suction requires the cup to be parallel to the top face with its center inside that face; position or angle errors lead to air leakage and failed picks. Bin picking of bolts additionally requires the specification of every grasped bolt. For bin picking, learning-based methods such as PPR-Net++~\cite{zeng2022pprnet} estimate 6D poses in stacked scenes but must be trained on data of each object and assume a known object size. We handle both tasks with the same method. \tabref{tab:related} summarizes the differences from related methods.

\begin{table*}[!t]
\caption{Comparison With Related Methods\label{tab:related}}
\centering
\setlength{\tabcolsep}{3.5pt}
\begin{tabular}{lllllll}
\toprule
Method & Training & Foundation features & CADs needed for $N$ specs & Output size & Cost vs.\ $N$ & Input\\
\midrule
FoundationPose~\cite{wen2024foundationpose} & Large-scale synthetic & Learned refiner/scorer & $N$ & No & $O(N)$ & RGB-D\\
SAM-6D~\cite{lin2024sam6d} & Large-scale synthetic & DINOv2 & $N$ & No & $O(N)$ & RGB-D\\
AlignPose~\cite{mikestikova2026alignpose} & None (frozen) & DINOv2 & $N$ (one per object) & No & $O(N)$ & Multi-view RGB\\
ICG~\cite{stoiber2022icg} & None & None & $N$ & No & $O(N)$ & RGB-D\\
NOCS-type~\cite{wang2019nocs} & Per category & Learned & 0 (category) & Yes (coarse) & $O(1)$ & RGB-D\\
CALIPER~\cite{gupta2026caliper} & \makecell[l]{Episodic training +\\ per-class enrollment} & DINOv2 & 0 (RGB-D enrollment per class) & Class only & -- & RGB-D\\
Ours & None & None & 1 parametric CAD & Yes (continuous) & $O(1)$ & RGB-D\\
\bottomrule
\end{tabular}\\[3pt]
\parbox{0.95\textwidth}{\footnotesize ``Cost vs.\ $N$'' refers to identifying the specification among $N$ candidates.}
\end{table*}

\section{Problem Formulation and Parametric CAD Model}\label{sec:problem}

\subsection{Problem Definition}
Given an aligned RGB-D image (color image $I$, depth map $D$, camera intrinsics $\mathbf K$), an instance mask $M$ obtained with text-prompted SAM~3/3.1~\cite{carion2025sam3,kirillov2023sam}, and a parametric CAD model, we seek the rotation $\R\in SO(3)$, the translation $\tvec\in\mathbb R^3$ in the camera frame, and the dimension vector $\Lvec\in\mathbb R^K$:
\begin{equation}
\theta^*=(\R^*,\tvec^*,\Lvec^*)=\arg\min_{\R,\tvec,\Lvec}\ \Lc(\R,\tvec,\Lvec;\,I,D,M).
\label{eq:problem}
\end{equation}
For bolts, $K=1$ and $L$ is the nominal length (from the bearing face to the tip); for cartons, $K=3$ and $\Lvec=(l,w,h)$. The specification follows directly from the continuous $\Lvec$ (e.g., the nearest standard length), without comparing scores among several CADs.

\subsection{Parametric CAD: Dimension-Differentiable Points, Edges, and SDF}
CAD import is fully automatic. Internal faces invisible from outside are removed. An SDF is built on a voxel grid (0.5\mm{} for bolts, 4\mm{} for boxes) with inside/outside determined by flood fill, so it depends neither on triangle orientation nor on a watertight mesh. Surface points are sampled on the zero level set of the SDF. Crease edges are mesh edges whose dihedral angle exceeds $30\dg$ and for which at least one adjacent planar region extends beyond a characteristic size, which automatically excludes threads finer than a pixel. Occluding contours (silhouette rims) are computed on a simplified mesh for the current viewpoint.

\begin{figure}[!t]
\centering
\includegraphics[width=\columnwidth]{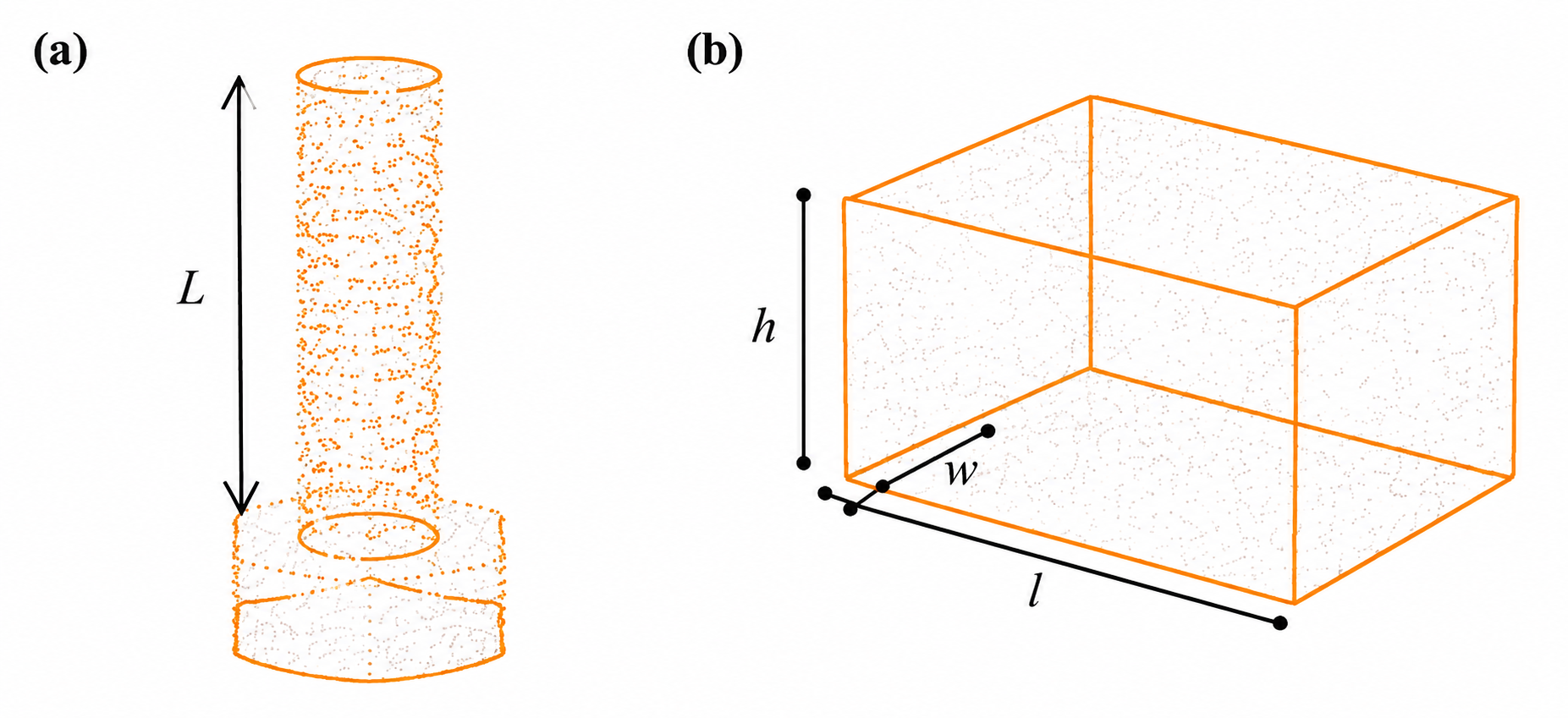}
\caption{Imported CAD models and automatically extracted geometry. Left: one M10 bolt CAD (M10$\times$30) whose constant cross-section segment (blue) is stretchable, so one model covers all lengths. Right: an untextured box CAD with three independently scalable axes. Orange: crease edges used by the RGB edge term.}
\label{fig:cad}
\end{figure}

The dimension annotation takes a few lines in a configuration file. For bolts, the constant-section segment $[a,b]=[3,27]$\mm{} along the CAD $z$-axis is declared stretchable (\emph{section} mode); for boxes, each of the three axes is declared scalable (\emph{scale} mode) (\figref{fig:cad}). At import, a reference position $\mathbf A$ and stretch coefficients $\mathbf u\in\mathbb R^K$ are precomputed for every model point, and the model point for any dimensions is
\begin{equation}
\x(\mathbf A,\mathbf u;\Lvec)=\mathbf A+\sum_{k=1}^{K}u_k\,L_k\,\mathbf e_{a_k},
\label{eq:stretch}
\end{equation}
where $\mathbf e_{a_k}$ is the unit vector of the axis associated with the $k$th dimension. In section mode, head points have $u_k=0$, points inside the constant-section segment vary linearly with their position, and points on the tip side are translated as a whole; in scale mode, $u_k$ is proportional to the normalized coordinate of the point along that axis, i.e., a global scaling. Points on the model edges are transformed by the same formula. The SDF is evaluated by mapping the query point back along the stretch axes into the reference CAD frame, so it is differentiable with respect to both pose and dimensions:
\begin{equation}
d(\mathbf q;\Lvec)=\mathrm{SDF}_{\mathrm{ref}}\big(\phi_{\Lvec}^{-1}(\mathbf q)\big)\,s(\Lvec),\qquad \mathbf q=\R^{\top}(\mathbf p-\tvec),
\label{eq:sdf}
\end{equation}
where $\phi_{\Lvec}$ is the stretch mapping of \eqref{eq:stretch} and $s(\Lvec)$ is a distance correction along the scaled directions. Because bolts and boxes share the same point, edge, and SDF interface, the subsequent loss and optimization are identical for both object types; only the CAD file and its annotation change.

\subsection{Notation and Projection}
A model point in the camera frame is $\mathbf p=\R\x+\tvec$, and its pixel projection is $\pi(\mathbf p)=(f_x p_x/p_z+c_x,\ f_y p_y/p_z+c_y)$. To make the three residuals commensurate, all image-space residuals are converted to millimeters by the factor $Z/f$, where $Z$ is the depth of the point and $f$ the focal length.

\section{Joint Optimization and Completeness Check}\label{sec:method}

\subsection{Loss Function}
The total loss has three terms. Every residual is expressed in millimeters, passed through the Geman--McClure kernel~\cite{geman1987gm}, and normalized by the number of valid points:
\begin{equation}
\begin{gathered}
\Lc=w_{\mathrm{3D}}\Ltd+w_{\mathrm{sil}}\Lsil+\lambda(\tau)\,\wedg\Ledge,\\
\rho(r^2;\sigma^2)=\frac{r^2\sigma^2}{r^2+\sigma^2}.
\end{gathered}
\label{eq:loss}
\end{equation}
The kernel is approximately quadratic for small residuals and saturates at $\sigma^2$ for large ones, so occlusion, wrong depth, and wrong edge correspondences cannot dominate the optimization. $\sigma$ is annealed from 7.5\mm{} to 3\mm{} in coarse fitting and fixed at 2\mm{} in fine fitting. The three terms are as follows.

\emph{1) Depth--SDF term $\Ltd$:} Depth points $\mathbf P_i$ inside the mask, after outlier removal, are transformed into the object frame and evaluated in the parametric SDF:
\begin{equation}
\Ltd=\frac{1}{|\mathcal P|}\sum_{i}\rho\Big(d\big(\R^{\top}(\mathbf P_i-\tvec);\Lvec\big)^2;\sigma^2\Big).
\label{eq:l3d}
\end{equation}
This term fixes the absolute position of the visible surface, the translation along the viewing direction, and the dimensions along the line of sight, and it is the basis for identifying the dimensions. However, real depth is smoothed at edges and quantized in steps, so this term alone cannot locate the object boundary precisely.

\emph{2) Silhouette term $\Lsil$:} Sampled CAD surface points $\x_j$ are projected into the image, where the distance transform $\mathrm{DT}_M$ of the mask exterior (zero inside the mask) is looked up:
\begin{equation}
\Lsil=\frac{1}{\sum_j v_j}\sum_j v_j\,\rho\Big(\big(\mathrm{DT}_M(\pi(\R\x_j+\tvec))\,Z_j/f\big)^2;\sigma^2\Big).
\label{eq:lsil}
\end{equation}
$v_j$ is an occlusion gate: if the observed depth at the pixel is closer than the model point (i.e., another object occludes it), $v_j=0$ and a projection outside the mask is not penalized. This term prevents the model from growing beyond the mask; when one end is covered, it provides only a lower bound on the dimension, which is exactly the case handled by the completeness check in \secref{sec:check}.

\emph{3) RGB edge term $\Ledge$:} For points $\x_l$ sampled on the model lines visible at the current pose (CAD crease edges plus view-dependent occluding contours), correspondences $\mathbf q_l$ are searched among Canny edges and mask contours. A correspondence must lie in a search band along the normal of the projected line (the band shrinks from 10\,px to 3\,px during fine fitting), and the image gradient direction must be within $20\dg$ of the model line normal; correspondences are re-associated every three iterations. The residual is the point-to-line distance:
\begin{equation}
\Ledge=\frac{1}{\sum_l w_l}\sum_l w_l\,\rho\Big(\big(\mathbf n_l^{\top}(\pi(\R\x_l+\tvec)-\mathbf q_l)\,Z_l/f\big)^2;\sigma_e^2\Big),
\label{eq:ledge}
\end{equation}
where $\mathbf n_l$ is the unit normal of the corresponding edge and $\sigma_e$ is 2\,px converted to millimeters at the point depth. In RGB, the creases of an object (the bolt hex head and tip face, the vertical edges of a carton) are much sharper than depth discontinuities, so this term provides an accurate lateral boundary constraint. $\lambda(\tau)$ ramps linearly from 0 to 1 over the first 30\% of the fine iterations so that wrong correspondences do not pull the solution away while the initial error is still large. All three weights are set to 1.

\subsection{Optimization: Multi-Start Levenberg--Marquardt}
The parameter increment is $\boldsymbol\delta=(\boldsymbol\omega,\boldsymbol\tau,\Delta\Lvec)\in\mathbb R^{6+K}$, and the update is $\R\leftarrow\R\exp([\boldsymbol\omega]_\times)$, $\tvec\leftarrow\tvec+\boldsymbol\tau$, $\Lvec\leftarrow\mathrm{clip}(\Lvec+\Delta\Lvec,\Lvec_{\min},\Lvec_{\max})$. Each iteration solves the damped normal equations~\cite{marquardt1963lm}
\begin{equation}
\big(\mathbf J^{\top}\mathbf W\mathbf J+\mu\,\mathrm{diag}(\mathbf J^{\top}\mathbf W\mathbf J)\big)\,\boldsymbol\delta=-\mathbf J^{\top}\mathbf W\mathbf r,
\label{eq:lm}
\end{equation}
where $\mathbf r$ stacks the residuals of the three terms and $\mathbf W$ combines the term weights, the occlusion gate, and the iteratively reweighted least-squares weight of the Geman--McClure kernel, $\rho'(r^2)=\sigma^4/(r^2+\sigma^2)^2$. The Jacobian $\mathbf J$ has $6+K$ columns and is computed by forward-mode automatic differentiation (one Jacobian-vector product per parameter). A step is accepted if the loss decreases, and then $\mu\leftarrow\mu/3$; otherwise $\mu\leftarrow4\mu$. All hypotheses are solved in parallel on the GPU.

To avoid local minima, coarse fitting uses 120 starts per mask (60 principal-axis directions $\times$ 2 in-plane angles, which cover one symmetry period). The dimensions are initialized to fixed values (bolts: $L=50$\mm; boxes: the asset size), and 20 iterations are run with the depth and silhouette terms only. The four hypotheses with the lowest loss and pairwise rotation differences above $10\dg$ are then refined for 15 iterations with the RGB edge term added, and the one with the lowest loss is returned. The discrete symmetries of the objects ($60\dg$ about the bolt axis and the 24 equivalent parameterizations of a box) do not change the loss and need no special treatment.

\emph{Complexity:} The cost per mask is $O(H\cdot M\cdot(6+K))$, where $H$ is the number of hypotheses and $M$ the number of residual points, independent of the number of candidate specifications $N$. In contrast, one CAD per specification runs once for each of the $N$ rigid CADs, at a cost of $O(N\cdot H\cdot M\cdot 6)$. Because of the stretch mapping and the extra Jacobian columns, a single parametric fit is slightly slower than one rigid fit (26.0 vs.\ 18.2\,s per image at $N=1$), but it is faster from $N=2$ on (\secref{sec:ncurve}).

\subsection{Completeness Check and Specification Identification}\label{sec:check}
Occlusion makes dimensions under-determined: when one end of a bolt is covered, both the silhouette and depth terms constrain only the visible part, and the fitted length is merely a lower bound; the same holds for the side of a tightly stacked carton that is hidden by its neighbors. We therefore propose a ground-truth-free completeness check. For each dimension $k$, both of its ends must be observed: (i)~the model points of the end that face the camera most directly agree with the observed depth within a tolerance; and (ii)~the object indeed ends beyond the end point, i.e., the region just outside the end face is neither covered by a nearer surface nor inside the mask (if the end face itself faces the camera, it only has to be visible). Only fits that pass the check for all dimensions are accepted for counting, specification identification, and grasping; the others are treated as lower bounds and deferred to a later frame (e.g., after the object on top has been removed).

For bolts, the specification is the standard length nearest to the estimated length. Real depth has a systematic bias of about 1\mm{} (\secref{sec:real}); a common offset can be estimated from the standard-length table alone and corrected, without any ground truth.

\section{Experimental Setup}\label{sec:setup}

\subsection{Datasets}
\begin{table*}[!t]
\caption{Datasets (To Be Released)\label{tab:datasets}}
\centering
\setlength{\tabcolsep}{4pt}
\begin{tabular}{llllll}
\toprule
Dataset & Type & Frames & Camera & Objects & Annotation\\
\midrule
\dset{bolt\_sim} & Isaac Sim 4.5 & 65 & \makecell[l]{1280$\times$800, Orbbec\\ Gemini 435Le intrinsics} & \makecell[l]{ISO 4017 M10, 10 lengths\\ (16--100\mm), 50--60 per image} & GT pose + length\\
\dset{bolt\_real} & Real & 100 & \makecell[l]{RealSense D435i,\\ 848$\times$480} & \makecell[l]{10 lengths $\times$ 3 = 30 per image,\\ random scatter} & \makecell[l]{No pose GT; exactly 3 per\\ length (count test)}\\
\dset{box\_sim} & Isaac Sim 4.5 & \makecell[l]{2000 (1363\\ evaluated)} & \makecell[l]{1280$\times$800,\\ same intrinsics} & \makecell[l]{Box asset 515$\times$365$\times$310\mm,\\ each axis $\times\,U(0.8,1.4)$} & GT pose + size\\
\dset{box\_real} & Real & 686 & \makecell[l]{RealSense D435i,\\ 848$\times$480} & \makecell[l]{Real cartons, unknown size\\ (median 520$\times$320$\times$240\mm)} & \makecell[l]{Pseudo-labels\\ (2932 boxes)}\\
\bottomrule
\end{tabular}\\[3pt]
\parbox{0.95\textwidth}{\footnotesize \dset{box\_sim}: 19548 matched instances; 11125 near-duplicates (pose difference $<3$\mm{} and $<1\dg$, mask IoU $>0.9$) and 2473 instances with fewer than 5000 points removed, leaving 5950 instances in 1363 frames.}
\end{table*}

The four datasets are summarized in \tabref{tab:datasets}. \emph{Simulated bolts} (\dset{bolt\_sim}) are random piles generated with PhysX rigid-body simulation in Isaac Sim 4.5~\cite{isaacsim}, with 50--60 ISO 4017 M10 hex bolts per image whose lengths are drawn uniformly from ten standard lengths. In the \emph{real bolt} set (\dset{bolt\_real}), three bolts of each of the ten lengths are scattered randomly in each of 100 images, mostly in a single layer with some overlaps; although there is no pose ground truth, ``exactly three per length'' enables a ground-truth-free count test. \emph{Simulated boxes} (\dset{box\_sim}) are randomly stacked in a container and viewed obliquely from about 3\,m; each of the three dimensions is multiplied independently by a factor drawn from $U(0.8,1.4)$ (about 412--721 $\times$ 292--511 $\times$ 248--434\mm), so sizes are continuous and no finite catalogue exists. The scenes are built and then emptied box by box, so consecutive frames are nearly identical, and duplicate instances are removed before evaluation. \emph{Real boxes} (\dset{box\_real}) are dense stacks of real cartons of unknown size viewed from the side.

\emph{Pseudo-labels for real boxes:} For \dset{box\_real}, pose and size annotations are generated with our method in two steps. First, among 5370 candidates, samples that cannot support 3D box fitting are filtered out automatically (heavily occluded, showing almost only one face, or having too few points). Then the remaining fits are reviewed box by box, and 387 abnormal fits (7.2\% of all candidates) are deleted, leaving 2932 (54.6\%). The pseudo-labels come from the same method and are intended for training and reference only; they are not used as ground truth for comparing methods, and \dset{box\_real} is evaluated mainly with ground-truth-free metrics.

\subsection{Segmentation}
Bolts are segmented with SAM~3.1 using the text prompt ``screw'', and boxes with SAM~3 using ``cardboard box''. The masks are released with the datasets, so SAM need not be run for reproduction. On \dset{bolt\_sim} (3559 bolts with visibility $\ge 0.1$), the instance recall (IoU $\ge 0.5$ and not merged) is 0.937 and the mIoU is 0.818. Only 3.0\% of the masks merge several bolts; the main issue is over-segmentation, since bolts crossed by another bolt are split into two parts in the image (11.2\%).

\subsection{Metrics}
\emph{Bolts:} MSSD (model points corresponding through $(\mathbf A,\mathbf u)$, minimized over the sixfold axial symmetry, so a length error shows up as a displacement of the tip), axis angle error, spin error about the axis (modulo $60\dg$), position error of the bearing-face center, pose\_ok (axis $<5\dg$, position $<2$\mm, spin $<5\dg$), and length classification accuracy (nearest standard length equals the ground truth). The \emph{both-ends-visible} subset contains bolts whose ground-truth head and outermost 15\% of the tip both lie inside the mask, so that errors can be attributed to the method itself. A per-specification query simulates ``return all bolts of length $c$'' and is evaluated by its precision (the fraction of returned bolts that truly have length $c$). \emph{Boxes:} among the 24 equivalent parameterizations (axis permutations with matching dimension permutations), the one with the smallest mean corner error is selected, and corner, center, rotation, and size errors are reported. \emph{Ground-truth-free metrics} (real data): silhouette IoU, depth residual, and RGB edge error.

\subsection{Baselines}
1)~\emph{One CAD per specification}: our LM is run once for each of the ten rigid CADs (same loss and parameters, with fixed dimensions), and the specification with the lowest loss is selected. 2)~\emph{FoundationPose}~\cite{wen2024foundationpose}: official refiner and scorer weights; the CAD is selected by the scorer, by render verification (the CAD whose rendered visible silhouette has the highest IoU with the mask), or given as the correct CAD (oracle). 3)~\emph{SAM-6D}~\cite{lin2024sam6d}: official PEM weights with DINOv2 ViT-L/14; the CAD is selected by the official ISM, by the PEM score, by render verification, or given as oracle. All methods use the same SAM masks, none is fine-tuned on bolts, and all metrics are computed with the same evaluation code. Because carton sizes are continuous and no catalogue of specifications can be imported, no such comparison is possible for boxes.

\subsection{Hardware and Software}
\begin{figure}[!t]
\centering
\subfloat[]{\includegraphics[height=5.2cm]{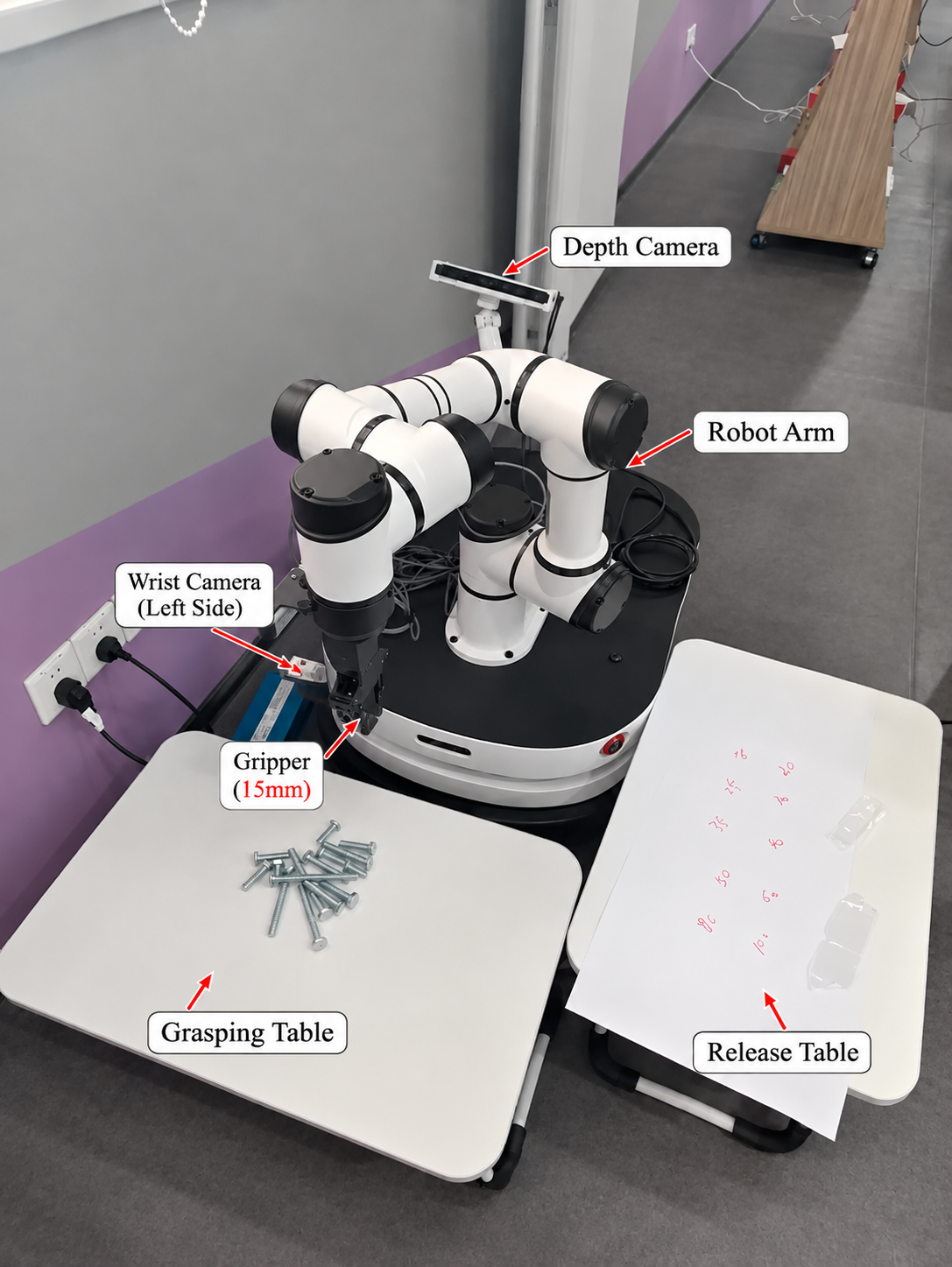}\label{fig:robots_a}}\hfil
\subfloat[]{\includegraphics[height=5.2cm]{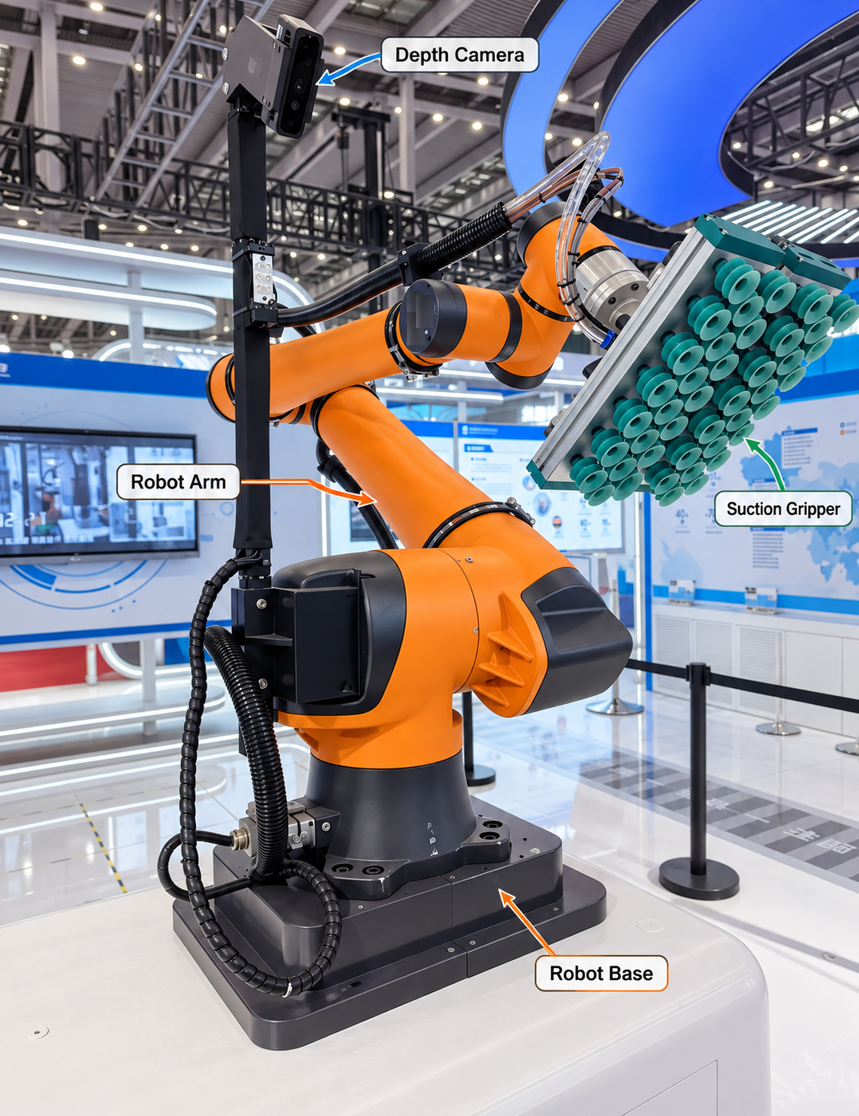}\label{fig:robots_b}}
\caption{Robotic systems used for validation. (a) Bolt-sorting cell: 6-axis arm with a one-axis parallel gripper (15\mm{} fingers), RealSense D435i camera, and ten sorting bins. (b) Depalletizing cell at a public industrial logistics exhibition: 6-axis industrial arm (40\,kg payload) with a 40\,cm $\times$ 40\,cm vacuum gripper picking real, filled logistics cartons; the D435i camera rotates with joint 1.}
\label{fig:robots}
\end{figure}

Offline experiments run on a multi-GPU server (Intel Xeon Platinum 8358P, NVIDIA RTX 4090, Ubuntu 22.04, Python 3.12, PyTorch 2.11). Main results and ablations run as four parallel processes on four GPUs; the $N$-curve timing is measured with a single process on an idle GPU. The robots use consumer laptops: an RTX 5060 laptop GPU for bolt sorting and an RTX 4060 laptop GPU for carton depalletizing. The two systems are shown in \figref{fig:robots}. The bolt-sorting cell uses a 6-axis arm with a one-axis parallel gripper (15\mm-wide fingers). The depalletizing cell uses a 6-axis industrial arm with a 40\,kg payload and a 40\,cm $\times$ 40\,cm vacuum gripper; its camera is mounted on a bracket that rotates with the first joint of the arm. Both systems use an Intel RealSense D435i RGB-D camera.

\section{Bolt Experiments: Discrete Specifications With Piecewise Stretching}\label{sec:bolts}

\subsection{Accuracy in Simulation}
\begin{table*}[!t]
\caption{Bolt Accuracy on \dset{bolt\_sim} (Ours, One Parametric CAD)\label{tab:bolt_sim}}
\centering
\begin{tabular}{lrccccccccc}
\toprule
Subset & $n$ & MSSD$<$2\,mm & MSSD$<$5\,mm & pose\_ok & Length cls. & Axis ($\dg$) & Spin ($\dg$) & Pos.\ (mm) & $|\Delta L|$ (mm)\\
\midrule
Both ends visible & 2500 & 0.865 & 0.952 & 0.929 & 0.964 & 0.56 & 0.94 & 0.50 & 0.34\\
All matched & 3336 & 0.666 & 0.759 & 0.817 & 0.793 & 0.68 & 1.09 & 0.53 & 0.50\\
Passed completeness check & 1767 & 0.922 & 0.985 & 0.971 & 0.984 & 0.50 & 0.88 & 0.50 & 0.32\\
\bottomrule
\end{tabular}\\[3pt]
\parbox{0.95\textwidth}{\footnotesize Angle and position errors are medians. Spin is the rotation about the bolt axis modulo $60\dg$.}
\end{table*}

\begin{figure*}[!t]
\centering
\subfloat[]{\includegraphics[height=4.6cm]{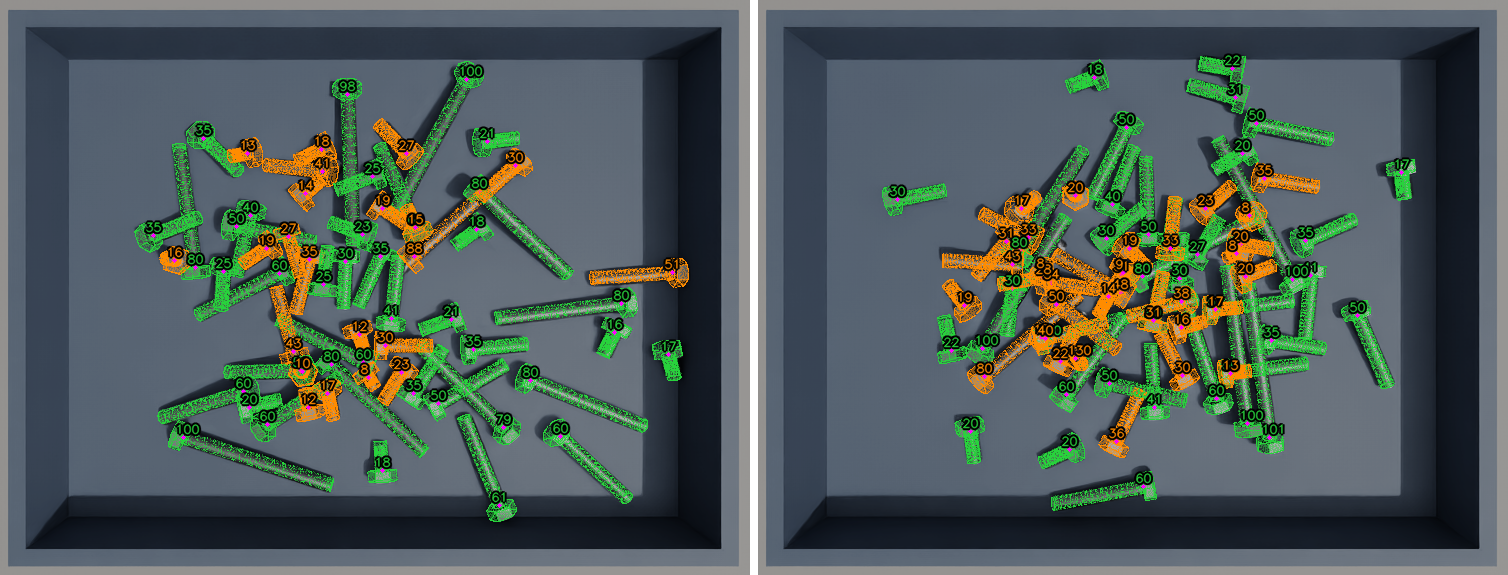}\label{fig:bolt_qual_a}}\hfil
\subfloat[]{\includegraphics[height=4.6cm]{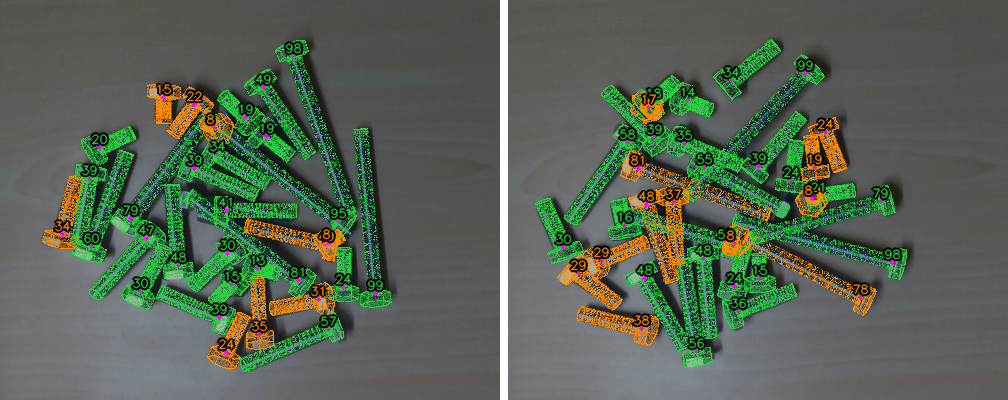}\label{fig:bolt_qual_b}}
\caption{Qualitative results on dense bolt piles: (a) simulation, (b) real. The CAD is projected with the estimated pose and length; green = passed the completeness check, orange = rejected (one end occluded); numbers are estimated lengths in mm.}
\label{fig:bolt_qual}
\end{figure*}

On the 2500 bolts with both ends visible (\tabref{tab:bolt_sim}), the length classification accuracy is 96.4\%, the median position error of the bearing-face center is 0.50\mm, and the median axis error is $0.56\dg$, i.e., sub-millimeter localization in simulation. On all matched bolts, including those with one occluded end, the accuracy drops to 79.3\%, and almost all errors are ``long estimated as short'': with one end covered, the length is only a lower bound. After the completeness check rejects such fits, the 1767 accepted bolts reach 98.4\%, at the price of confirming only about half of the bolts per frame and deferring the rest to later frames. Qualitative results are shown in \figref{fig:bolt_qual}.

\subsection{Continuous Length Estimation}
\begin{figure}[!t]
\centering
\includegraphics[width=0.92\columnwidth]{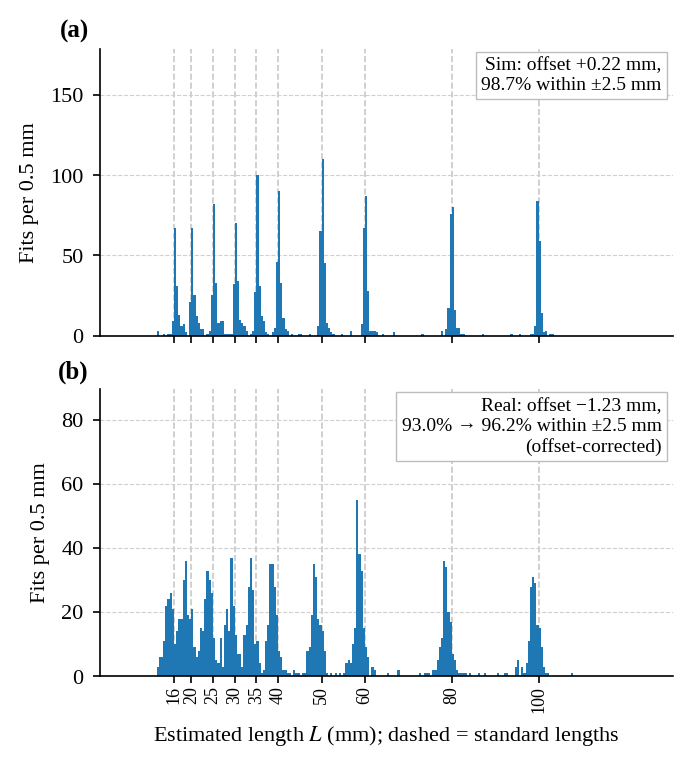}
\caption{Distribution of the continuously estimated bolt length (accepted fits). (a) Simulation; (b) real. Dashed lines mark the ten standard lengths. Each peak is sub-millimeter wide although the method never sees a discrete catalogue.}
\label{fig:hist}
\end{figure}

Our method outputs a continuous length rather than a discrete class. Among the accepted fits, 98.7\% lie within $\pm2.5$\mm{} of a standard length, the common offset is only 0.22\mm, and the peak width at each standard length is 0.34--0.47\mm{} (\figref{fig:hist}a). Real data (\figref{fig:hist}b) show equally clear peaks centered at the standard lengths, but with an overall offset of $-1.23$\mm, which is explained in \secref{sec:real}.

\subsection{Comparison With FoundationPose, SAM-6D, and One CAD per Specification}\label{sec:compare}
\begin{table*}[!t]
\caption{Comparison on \dset{bolt\_sim} With $N=10$ Specifications (Both-Ends-Visible Subset)\label{tab:compare}}
\centering
\begin{tabular}{lcccccccc}
\toprule
Method & MSSD$<$2 & MSSD$<$5 & pose\_ok & Length cls. & Axis ($\dg$) & Spin ($\dg$) & Pos.\ (mm) & Cls.\ w/ check\\
\midrule
Ours (1 parametric CAD) & \textbf{0.865} & 0.952 & \textbf{0.929} & \textbf{0.964} & 0.56 & \textbf{0.94} & 0.50 & 0.984\\
FoundationPose, scorer selects CAD & 0.000 & 0.008 & 0.043 & 0.002 & 74.16 & 12.64 & 25.71 & 0.007\\
FoundationPose + render verification & 0.776 & 0.933 & 0.760 & 0.918 & 0.74 & 1.74 & 0.43 & 0.976\\
FoundationPose, oracle CAD & 0.820 & 0.946 & 0.766 & 1 (given) & 0.73 & 1.79 & 0.42 & --\\
SAM-6D official (ISM selects CAD) & 0.146 & 0.296 & 0.508 & 0.178 & 0.78 & 3.41 & 0.68 & 0.719\\
SAM-6D, PEM score selects CAD & 0.279 & 0.512 & 0.555 & 0.413 & 0.48 & 3.23 & 0.55 & 0.899\\
SAM-6D + render verification & 0.694 & 0.959 & 0.592 & 0.953 & 0.32 & 3.12 & 0.49 & 0.985\\
SAM-6D, oracle CAD & 0.724 & 0.976 & 0.590 & 1 (given) & 0.32 & 3.22 & 0.49 & --\\
\bottomrule
\end{tabular}\\[3pt]
\parbox{0.95\textwidth}{\footnotesize All methods use the same SAM masks; no method is fine-tuned on bolts; all metrics are computed by the same evaluation code. ``Render verification'' selects the CAD whose rendered visible silhouette has the highest IoU with the mask. Bold: best among methods that are not given the correct CAD.}
\end{table*}

The FoundationPose scorer is designed only to rank pose hypotheses of the same CAD and cannot compare different CADs (\tabref{tab:compare}); selecting the CAD by its score gives nearly zero length accuracy. The official SAM-6D pipeline selects the CAD by comparing DINOv2 features with templates, and after the 224\,px crop the absolute scale is lost, so lengths are essentially not distinguished. With render verification, which can compare CADs, both become usable for classification, but their cost is proportional to the number of specifications. Even with the correct CAD (oracle), both have clearly larger spin errors (hex-head orientation) than our method ($1.79\dg$/$3.22\dg$ vs.\ $0.94\dg$) and lower pose\_ok (0.766/0.590 vs.\ 0.929); the spin error directly determines whether a parallel gripper can align with the flats of the hex head. With one CAD, our method reaches a classification accuracy comparable to one CAD per specification (0.984 vs.\ 0.994 with the check). The length confusion matrices after the check are shown in \figref{fig:confusion}; the full classification and per-specification query results are given in the supplementary material.

\begin{figure*}[!t]
\centering
\includegraphics[width=0.9\textwidth]{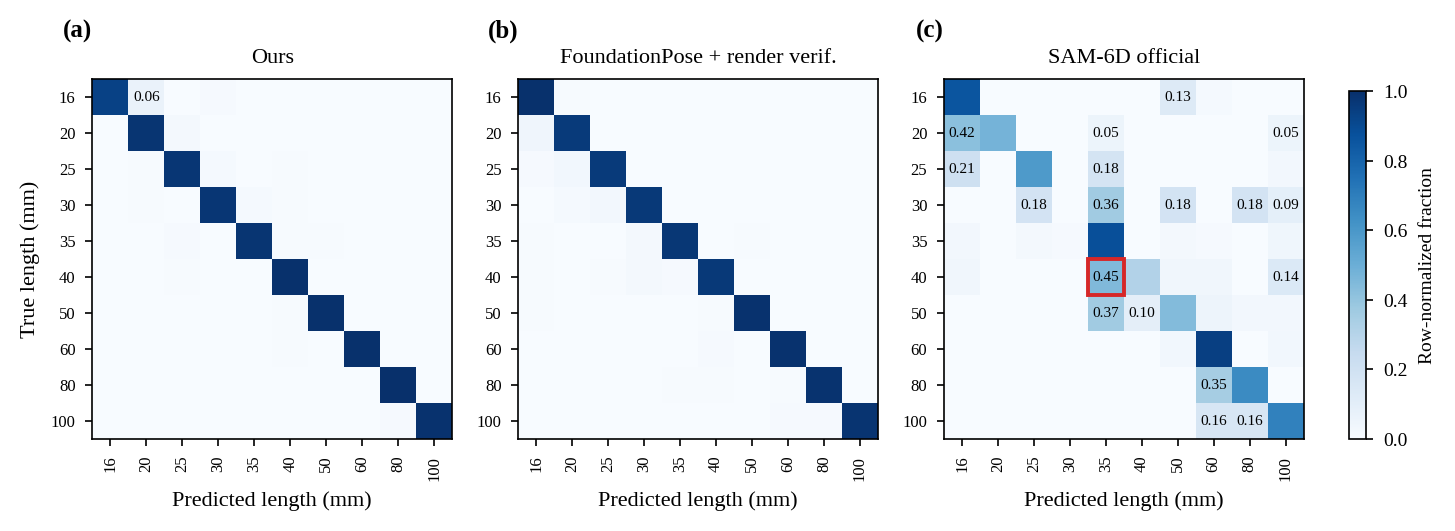}
\caption{Length confusion matrices on \dset{bolt\_sim} after the completeness check: (a) ours, (b) FoundationPose + render verification, (c) official SAM-6D. Rows are normalized by the true length; the official SAM-6D pipeline confuses both adjacent and distant lengths.}
\label{fig:confusion}
\end{figure*}

\subsection{Effect of the Number of Specifications $N$: Time and Accuracy}\label{sec:ncurve}
To evaluate the effect of the number of specifications, only the $N$ shortest lengths ($N=1,\dots,10$) are identified. Timing is measured on the same eight images (about 64 masks each) and covers pose estimation and specification identification only, excluding SAM and CAD import.

\begin{table}[!t]
\caption{Fitting Time (s per Image) and Query Precision (With Completeness Check) Versus the Number of Specifications $N$\label{tab:ncurve}}
\centering
\setlength{\tabcolsep}{3pt}
\begin{tabular}{lcccccc}
\toprule
Method & $N$=1 & $N$=2 & $N$=5 & $N$=10 & \makecell{Prec.\\ $N$=1} & \makecell{Prec.\\ $N$=10}\\
\midrule
Ours (1 param.\ CAD) & 26.0 & 26.0 & 26.0 & 26.0 & \textbf{0.902} & 0.962\\
One CAD per spec & 18.2 & 36.2 & 88.7 & 177.8 & 0.462 & 0.965\\
FoundationPose + RV & 20.0 & 40.1 & 100.8 & 218.1 & 0.282 & 0.919\\
SAM-6D official & 2.0 & 2.1 & 2.6 & 3.2 & 0.440 & 0.867\\
SAM-6D + RV & 5.4 & 10.1 & 22.5 & 38.9 & 0.440 & 0.939\\
\bottomrule
\end{tabular}\\[3pt]
\parbox{0.95\columnwidth}{\footnotesize RV: render verification. ``One CAD per spec'' uses the same LM as ours.}
\end{table}

\begin{figure*}[!t]
\centering
\includegraphics[width=0.85\textwidth]{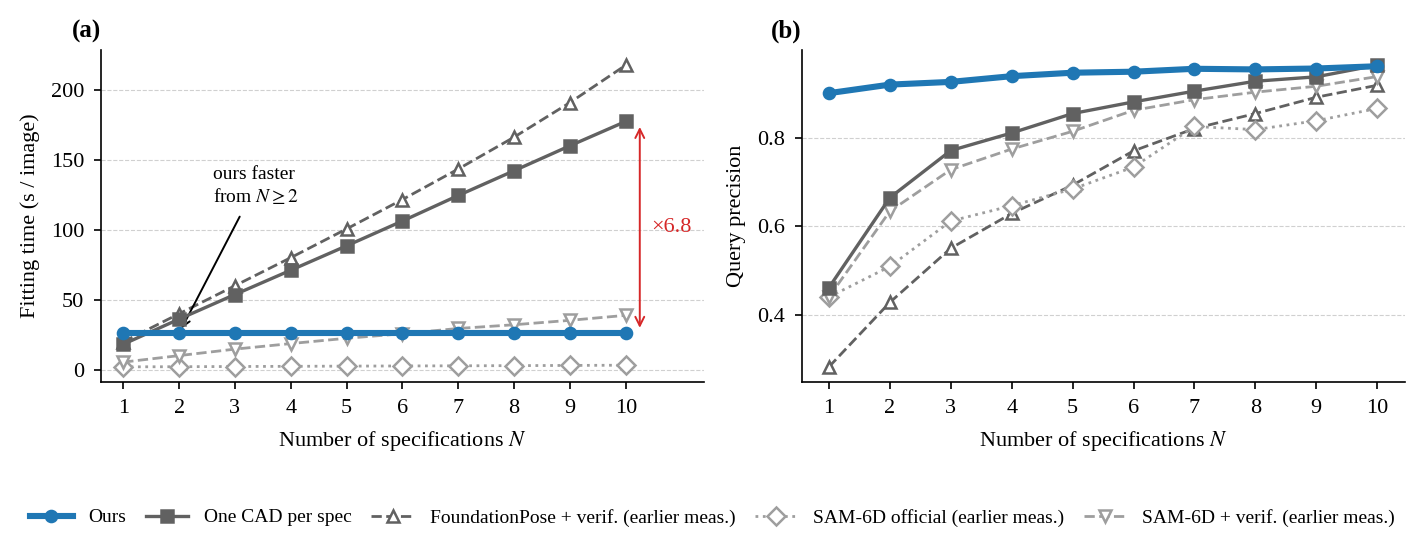}
\caption{Effect of the number of specifications $N$ (only the $N$ shortest lengths are queried). (a) Fitting time per image: ours is constant, per-specification pipelines grow linearly. (b) Query precision with the completeness check: ours stays above 0.90 even for $N=1$, where out-of-catalogue bolts are forced into short CADs by discrete methods.}
\label{fig:ncurve}
\end{figure*}

The time of our method does not depend on $N$ (\tabref{tab:ncurve} and \figref{fig:ncurve}a; 26.0\,s per image, about 0.41\,s per mask). One CAD per specification grows linearly from 18.2\,s at $N=1$ to 177.8\,s at $N=10$. Our method is slightly slower at $N=1$ because of the stretch mapping and the extra Jacobian column, faster from $N=2$ on, and takes 1/6.8 of the time at $N=10$. FoundationPose with render verification also grows linearly with $N$. The official SAM-6D pipeline is the fastest, but its classification accuracy is only 0.160 without and 0.719 with the check.

Regarding accuracy, when only the $N$ shortest lengths are identified, one CAD per specification can only choose among these $N$ CADs, so longer bolts are forced into short CADs. Our method estimates a continuous length, so a long bolt is never classified as short as long as both ends are visible. At $N=1$, the query precision with the check (\figref{fig:ncurve}b) is 0.902 for our method, 0.462 for one CAD per specification, 0.282 for FoundationPose, and 0.440 for SAM-6D. This matters in practice, because bins on production lines often contain specifications outside the catalogue.

\subsection{Ablation of the RGB Edge Term}\label{sec:bolt_ablation}
\begin{table*}[!t]
\caption{Ablation of the RGB Edge Term on Bolts (Both-Ends-Visible Subset for Simulation)\label{tab:bolt_abl_sim}}
\centering
\setlength{\tabcolsep}{3.5pt}
\begin{tabular}{lccccccccc}
\toprule
Setting & MSSD$<$2 & MSSD$<$5 & pose\_ok & Length cls. & Axis ($\dg$) & Spin ($\dg$) & Pos.\ (mm) & $|\Delta L|$ (mm) & Cls.\ w/ check\\
\midrule
Sim: depth + silhouette & 0.867 & 0.958 & 0.926 & 0.964 & 0.50 & 0.71 & 0.52 & 0.46 & 0.982\\
Sim: + RGB edge (ours) & 0.865 & 0.952 & 0.929 & 0.964 & 0.56 & 0.94 & 0.50 & 0.34 & 0.984\\
\midrule
Sim + 2\,mm depth noise: depth + silhouette & 0.423 & 0.908 & 0.397 & 0.953 & 0.72 & 6.37 & 0.94 & 0.69 & 0.991\\
Sim + 2\,mm depth noise: + RGB edge & \textbf{0.715} & 0.920 & \textbf{0.792} & 0.952 & 0.75 & \textbf{2.11} & 0.84 & 0.37 & 0.989\\
\bottomrule
\end{tabular}
\end{table*}

\begin{table*}[!t]
\caption{Ablation of the RGB Edge Term on \dset{bolt\_real} (No Pose Ground Truth)\label{tab:bolt_abl_real}}
\centering
\begin{tabular}{lccccccc}
\toprule
Setting & Length offset (mm) & Peak width (mm) & \makecell{Within $\pm$2.5\,mm\\ (raw / corr.)} & \makecell{Excess over 3\\ (raw / corr.)} & \makecell{Misclass.\\ lower bound} & Edge err.\ (px) & Sil.\ IoU\\
\midrule
Depth + silhouette & $-1.97$ & 1.17 & 0.820 / 0.960 & 53 / 26 & 1.51\% & 1.27 & 0.852\\
+ RGB edge (ours) & $-1.23$ & 1.01 & 0.930 / 0.962 & 21 / 16 & 0.97\% & 1.20 & 0.856\\
\bottomrule
\end{tabular}
\end{table*}

\begin{figure}[!t]
\centering
\includegraphics[width=0.9\columnwidth]{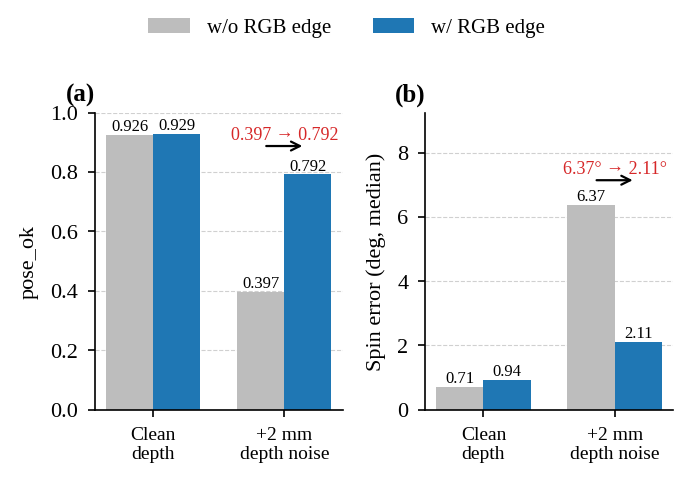}
\caption{RGB edge ablation on \dset{bolt\_sim} (both ends visible). The edge term matters little with ideal depth but recovers spin and pose accuracy when 2\,mm noise is added to the depth.}
\label{fig:bolt_ablation}
\end{figure}

With ideal noise-free simulated depth, depth and silhouette already constrain the bolts well: adding the RGB edge term leaves the metrics essentially unchanged, and the spin error even rises slightly from $0.71\dg$ to $0.94\dg$ (\tabref{tab:bolt_abl_sim} and \figref{fig:bolt_ablation}). Real depth is different. When 2\,mm noise is added to the simulated depth, the orientation of the hex head (only 6.69\,mm high) within its $60\dg$ symmetry period becomes almost indistinguishable in depth: with depth and silhouette only, pose\_ok drops to 0.397 and the spin error rises to $6.37\dg$. With the RGB edge term, pose\_ok recovers to 0.792, the spin error drops to $2.11\dg$, and MSSD$<$2\,mm rises from 0.423 to 0.715. On real bolts (\tabref{tab:bolt_abl_real}), the RGB edge term reduces the length offset from $-1.97$\mm{} to $-1.23$\mm, raises the fraction within $\pm2.5$\mm{} from 0.820 to 0.930, and lowers the misclassification lower bound of the count test from 1.51\% to 0.97\%. Thus, the main role of the RGB edge term is to counter the noise and degradation of real depth, in line with the sim-to-real analysis in \secref{sec:real}.

\subsection{Real Bolts: Ground-Truth-Free Evaluation and Sim-to-Real Gap}\label{sec:real}
\begin{figure*}[!t]
\centering
\includegraphics[width=0.78\textwidth]{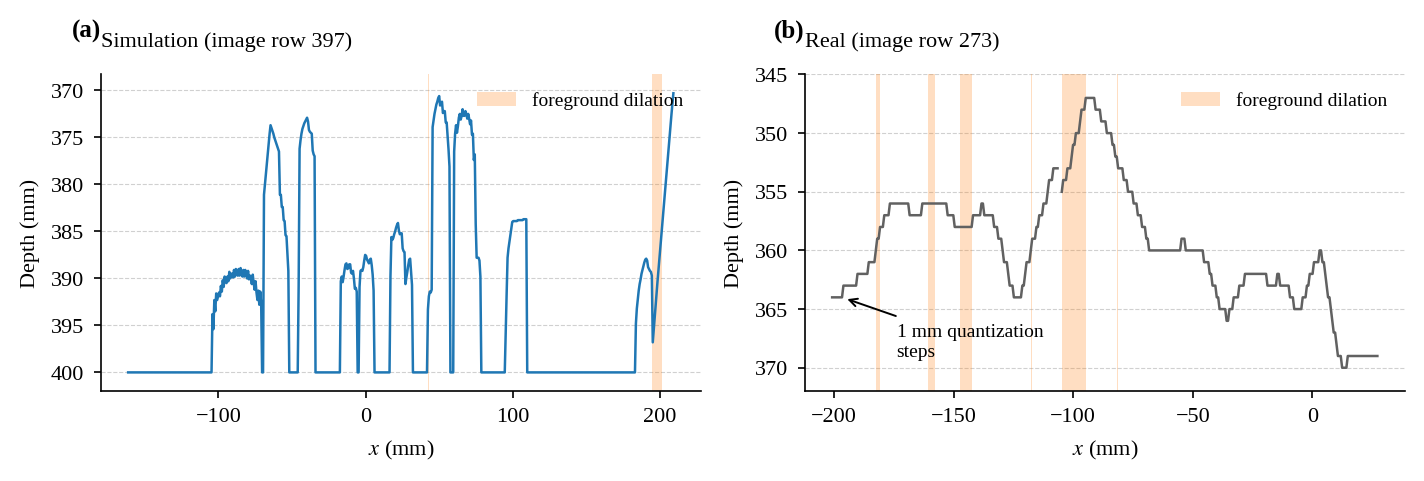}
\caption{Sim-to-real gap. Depth profiles along one image row across several bolts: (a) simulation shows sharp steps; (b) the real D435i shows 1\,mm quantization steps, smoothing, and foreground dilation (shaded).}
\label{fig:depth_profile}
\end{figure*}

\emph{Sim-to-real gap:} The length offset is nearly constant over 16--100\mm, indicating that the depth scale is correct and that the bias comes from the end points. Further analysis (\figref{fig:depth_profile}) shows that the main problem of real depth is not noise but 1\,mm quantization, in-camera smoothing, and foreground dilation: the depth foreground area is 1.36 times the RGB mask area (1.10 in simulation), and the fitted height of the axis of M10 bolts lying flat is 3.85\mm{} above the table (median), whereas it is physically at least 5\mm; i.e., depth ``flattens'' the bolts. Real RGB has lower edge contrast than simulation (Sobel 9.3 vs.\ 16.6) and specular highlights, but the hex-head creases and the tip remain sharp (see the supplementary material), which explains why the RGB edge term is effective on real data.

\begin{figure*}[!t]
\centering
\includegraphics[width=0.78\textwidth]{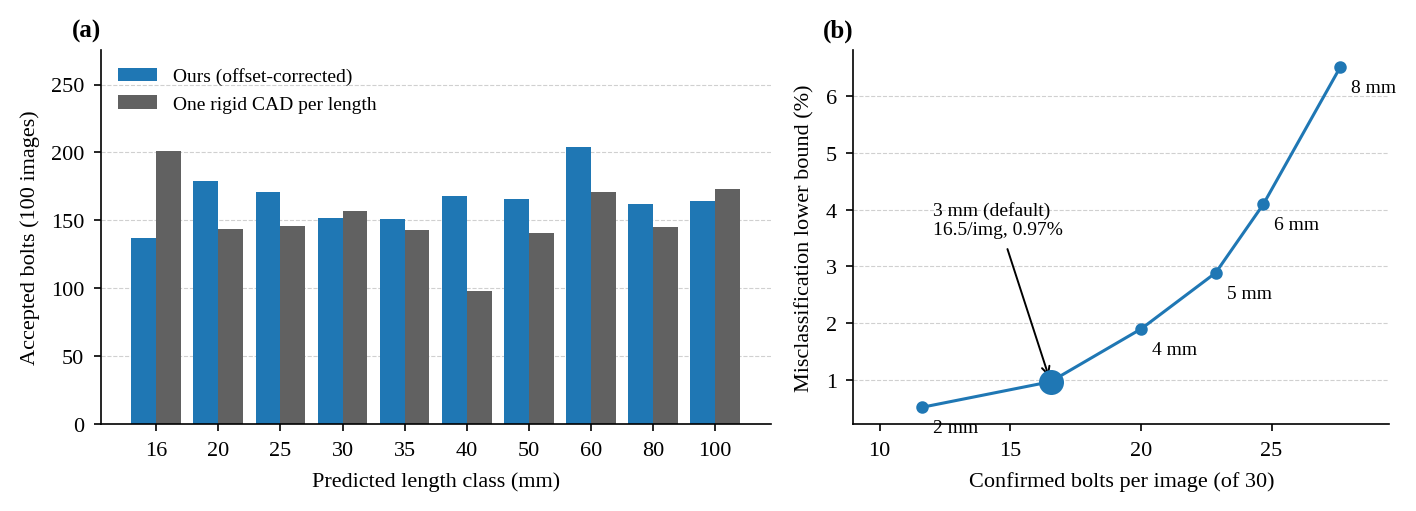}
\caption{Ground-truth-free evaluation on \dset{bolt\_real}. (a) Number of bolts confirmed per length class over 100 images (300 per class exist). (b) Completeness-check depth tolerance: confirmed bolts per image versus the misclassification lower bound from the count test.}
\label{fig:count}
\end{figure*}

\emph{Count test:} Each image contains exactly three bolts of each length, so any count above three for a class must be wrong, which yields a ground-truth-free lower bound on the misclassification rate (swaps within three bolts cannot be detected). The common length offset is estimated from the standard-length table only; estimating it separately on odd and even frames gives $-1.24$\mm{} and $-1.22$\mm, showing that the estimate is stable. After correction, the excess is 16 bolts and 16.5 bolts per image are confirmed on average (out of 30). The misclassification lower bound of our method is 0.97\%, lower than the 1.84\% of one CAD per specification (which confirms 15.2 bolts per image). The depth tolerance of the completeness check trades the number of bolts confirmed per frame against the error rate (\figref{fig:count}b): with 2\mm, 11.6 bolts per image are confirmed with a lower bound of 0.52\%; with 3\mm, 16.5 and 0.97\%; and with 8\mm, 27.6 and 6.51\%. We use 3\mm{} by default.

\subsection{Closed-Loop Sorting of Dense Real Bolt Piles}
We ran 200 consecutive sorting cycles on the real cell. In each cycle, one RGB-D image is captured; the full 6D poses and lengths of the bolts that pass the completeness check are used to infer which bolts lie on top of which, one top-layer bolt not covered by any other bolt is selected, and the parallel gripper picks it and places it into the bin of its estimated length. Perception runs on an RTX 5060 laptop GPU, with 1--15 bolts in view per cycle.

\begin{table}[!t]
\caption{Closed-Loop Bolt Sorting on the Real Robot (200 Cycles)\label{tab:bolt_robot}}
\centering
\begin{tabular}{p{0.52\columnwidth}p{0.36\columnwidth}}
\toprule
Metric & Result\\
\midrule
Valid target availability ($\ge$1 accepted, graspable top-layer bolt in the frame) & 200/200 (100\%)\\
Grasp success rate & 182/200 (91.0\%)\\
Sorting accuracy (among successful grasps) & 178/182 (97.8\%)\\
End-to-end one-shot sorting success & 178/200 (89.0\%)\\
Perception time per cycle (RTX 5060 laptop) & 2.3--3.1\,s (mean $\approx$2.6\,s); 3.0--3.7\,s incl.\ communication\\
Robot pick-and-place cycle & 12.3--14.7\,s\\
\bottomrule
\end{tabular}
\end{table}

In all 200 cycles (\tabref{tab:bolt_robot}), the perception system found at least one accepted and directly graspable bolt in the current frame. The grasp success rate is 91.0\%, the sorting accuracy among successful grasps is 97.8\%, and the end-to-end one-shot success rate is 89.0\%. All 18 failures occurred when a fingertip touched a neighboring bolt during descent and could not reach both sides of the target; no bolt was dropped, and no grasp missed because of a pose error. These failures stem from the size of the parallel gripper and the simple greedy selection policy, and could be addressed with narrower fingertips or collision screening of the grasp pose. The real sorting accuracy of 97.8\% is consistent with the simulated accuracy of accepted fits (98.4\%) and with the misclassification lower bound of the count test (0.97\%). Perception takes 2.3--3.1\,s, about 16--25\% of the robot cycle (12.3--14.7\,s). 

\section{Carton Experiments: Unknown Continuous Sizes With Three-Axis Scaling}\label{sec:boxes}
In depalletizing, the suction cup must lie flat on the top face of the carton and entirely within it to build enough vacuum; small angle or position errors cause air leakage and failed picks. Logistics cartons vary continuously in length, width, and height, which are unknown in advance, so fixed-CAD methods such as SAM-6D and FoundationPose cannot be applied directly. In this section we use the same code, replace the CAD with one untextured cuboid annotated with three-axis scaling, and estimate the pose and the three dimensions of each carton.

\subsection{Accuracy in Simulation}
\begin{table*}[!t]
\caption{Box Accuracy on \dset{box\_sim} (Deduplicated, 5950 Boxes With Continuous Random Sizes)\label{tab:box_sim}}
\centering
\setlength{\tabcolsep}{4pt}
\begin{tabular}{lrccccccccc}
\toprule
Subset & $n$ & Corner med.\ (mm) & $<$10\,mm & $<$20\,mm & $<$50\,mm & Center (mm) & Rot.\ ($\dg$) & Size err.\ (mm) & Max-edge err.\ (mm)\\
\midrule
All & 5950 & 10.7 & 0.446 & 0.651 & 0.735 & 8.0 & 0.24 & 9.0 & 12.4\\
Passed completeness check & 1218 & 8.6 & 0.728 & 0.966 & 0.981 & 6.4 & 0.22 & 7.3 & 9.1\\
\bottomrule
\end{tabular}\\[3pt]
\parbox{0.95\textwidth}{\footnotesize Errors are medians after taking the minimum over the 24 equivalent box parameterizations.}
\end{table*}

\begin{figure*}[!t]
\centering
\includegraphics[width=\textwidth]{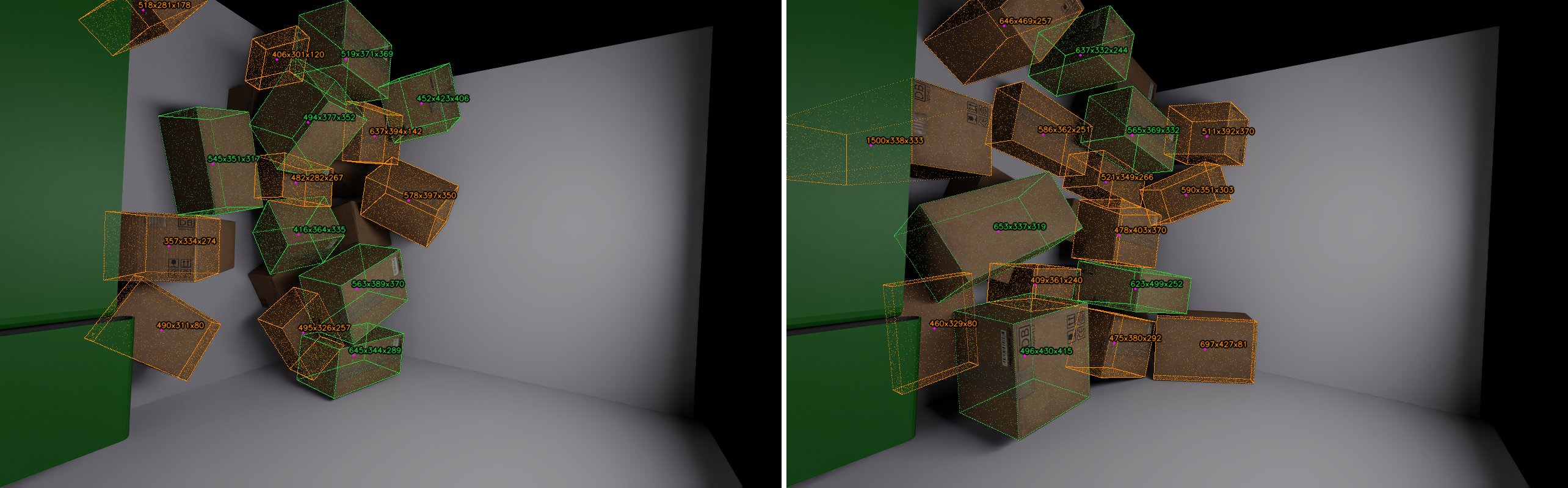}\\[2pt]
\includegraphics[width=0.72\textwidth]{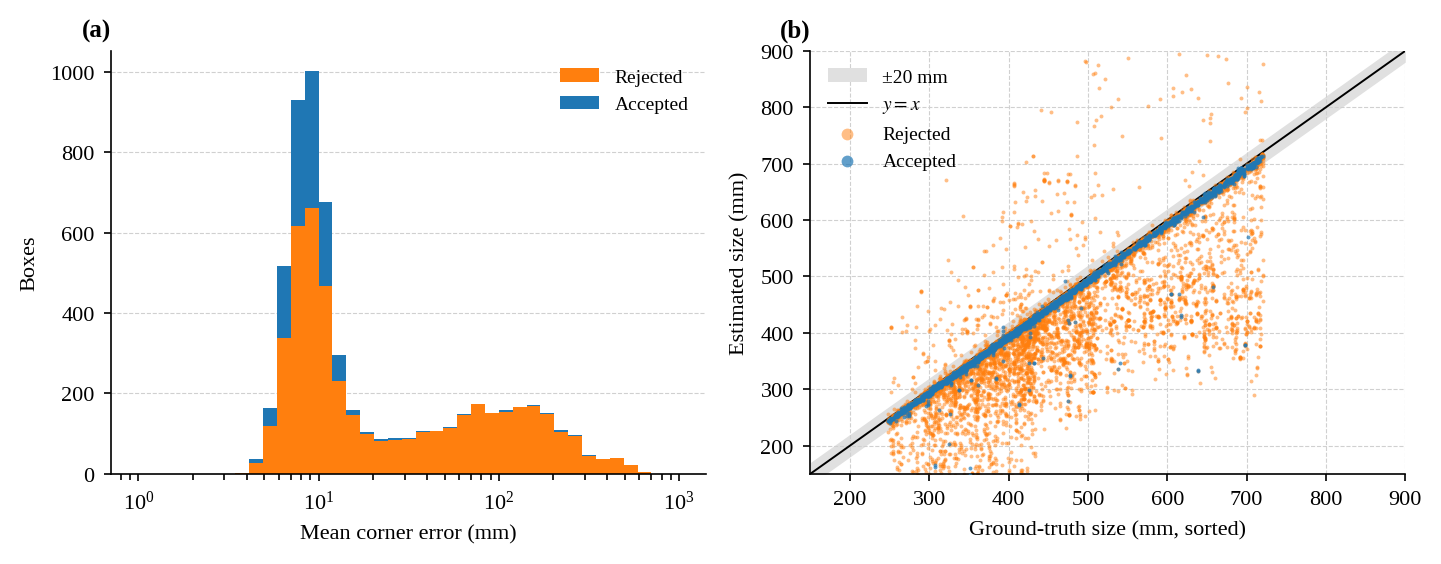}
\caption{Box results in simulation. Top: estimated boxes projected onto the image (green = accepted, orange = rejected; numbers = estimated size in mm). Bottom: distribution of corner errors and estimated versus ground-truth dimensions.}
\label{fig:box_sim}
\end{figure*}

Over all 5950 boxes, the median corner error is 10.7\mm{} and the median rotation error $0.24\dg$ (\tabref{tab:box_sim} and \figref{fig:box_sim}); for the 1218 boxes that pass the completeness check, the median corner error is 8.6\mm{} and 96.6\% are below 20\mm. As with a bolt whose end is covered, the side of a tightly stacked box hidden by its neighbors is not visible, so the dimension along it is only a lower bound and is underestimated. The completeness check rejects almost all such fits, at the price of a low acceptance rate per frame (20.5\%). In addition, sizes are systematically underestimated by about 1.5\%: the simulated carton asset has chamfers and folded flaps, the ground truth is taken from its outer bounding box, and our CAD is a sharp-edged cuboid.

\subsection{Real Cartons}\label{sec:box_real}
\begin{table}[!t]
\caption{Results on \dset{box\_real} (GT-Free Metrics; Pseudo-Label Agreement for Reference Only)\label{tab:box_real}}
\centering
\setlength{\tabcolsep}{3pt}
\begin{tabular}{lcc}
\toprule
Metric (median) & All fits (2932) & \makecell{Passed check\\ (279, 9.5\%)}\\
\midrule
Silhouette IoU & 0.903 & 0.950\\
Depth residual (mm) & 4.08 & 3.80\\
RGB edge error (px) & 0.84 & 0.94\\
Corner diff.\ to pseudo-label (mm) & 26.2 & 6.1\\
\makecell[l]{Center / rotation / size\\ diff.\ to pseudo-label} & \makecell{20.2\,mm / $1.44\dg$\\ / 17.5\,mm} & \makecell{3.5\,mm / $0.62\dg$\\ / 3.7\,mm}\\
\bottomrule
\end{tabular}\\[3pt]
\parbox{0.95\columnwidth}{\footnotesize Pseudo-labels are produced by the same type of fitting plus manual review; they are not independent ground truth and are not used to compare methods.}
\end{table}

\begin{figure*}[!t]
\centering
\includegraphics[width=\textwidth]{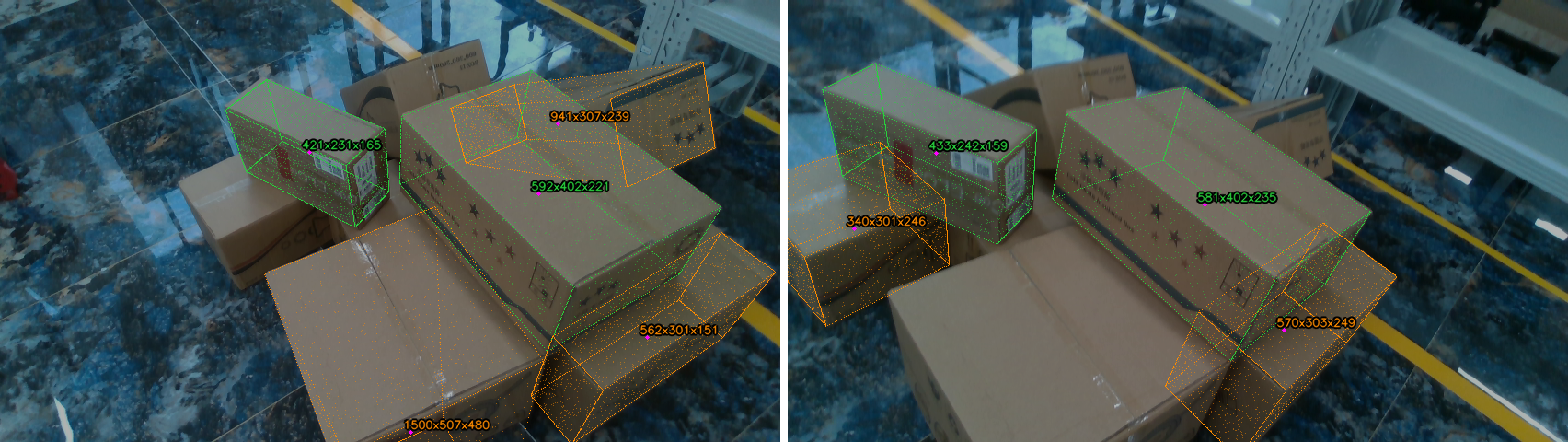}\\[2pt]
\includegraphics[width=0.78\textwidth]{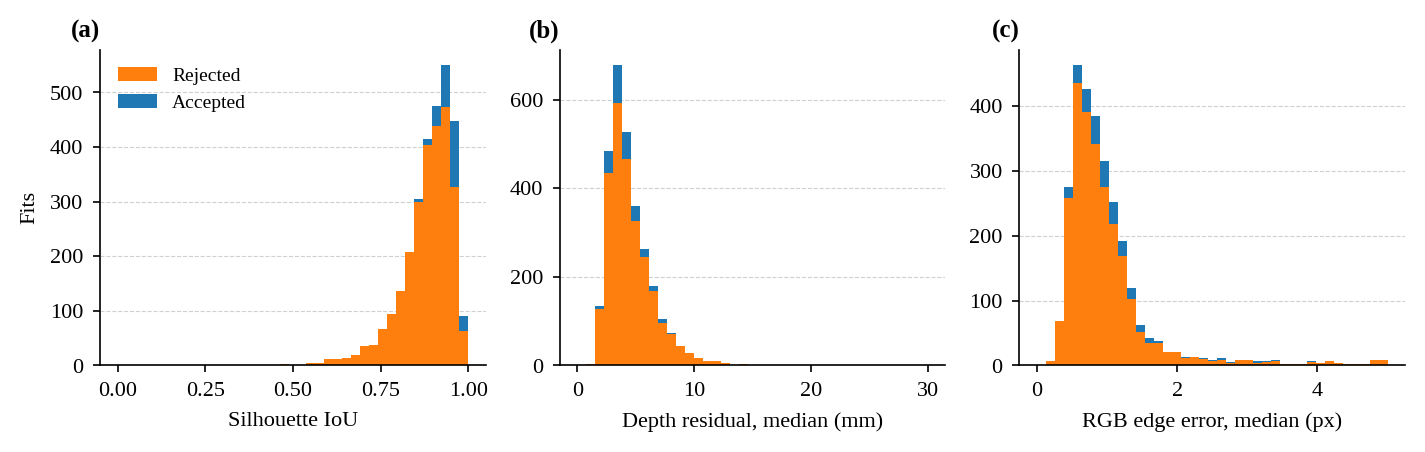}
\caption{Results on real stacked cartons. Top: estimated boxes projected onto the image (green = accepted, orange = rejected). Bottom: distributions of the ground-truth-free metrics, (a) silhouette IoU, (b) depth residual, and (c) RGB edge error.}
\label{fig:box_real}
\end{figure*}

\dset{box\_real} consists of dense stacks seen from the side, in which the sides or bottoms of most boxes below the top layer are hidden by neighboring boxes. Because the completeness check requires both ends of all three axes to be observed, only 9.5\% of the instances pass this strict check in a single frame; the accepted boxes have a median silhouette IoU of 0.950 and an RGB edge error of 0.94\,px. Their median corner difference to the pseudo-labels is 6.1\mm, compared with 26.2\mm{} over all boxes (\tabref{tab:box_real}); the difference stems mainly from under-determined dimensions in occluded directions. The 9.5\% refers to all boxes in a frame; for depalletizing, it suffices that a top-layer box passes the check in each frame. As in bolt sorting, the system uses the full 6D poses and three dimensions of the accepted boxes to infer which boxes lie on top of which and to decide the picking order; boxes that are covered or occluded are observed again in later frames after the upper layer has been removed. Qualitative results and the distributions of the ground-truth-free metrics are shown in \figref{fig:box_real}.

\subsection{Ablation of the RGB Edge Term}\label{sec:box_ablation}
The two runs differ in one respect only: the weight of the RGB edge term is $\wedg=1$ (ours) or 0. Everything else (SAM masks, starts, depth and silhouette terms, iterations, completeness check, and evaluation) is identical.

\begin{table*}[!t]
\caption{Ablation of the RGB Edge Term on \dset{box\_sim} (Medians, W/o RGB \ra{} W/ RGB)\label{tab:box_abl_sim}}
\centering
\begin{tabular}{lrcccccc}
\toprule
Subset & $n$ & Corner (mm) & $<$10\,mm & Center (mm) & Size err.\ (mm) & Max-edge err.\ (mm) & Rot.\ ($\dg$)\\
\midrule
All boxes & 5950 & 15.6 \ra{} \textbf{10.7} ($-$31\%) & 14.0\% \ra{} \textbf{44.6\%} & 11.8 \ra{} \textbf{8.0} & 13.1 \ra{} \textbf{9.0} & 20.7 \ra{} \textbf{12.4} ($-$40\%) & 0.06 \ra{} 0.24\\
Both pass the check & 1092 & 11.0 \ra{} \textbf{8.6} ($-$22\%) & 29.9\% \ra{} \textbf{74.2\%} & 8.1 \ra{} \textbf{6.3} & 9.6 \ra{} \textbf{7.2} & 11.9 \ra{} \textbf{8.9} & 0.05 \ra{} 0.22\\
\bottomrule
\end{tabular}\\[3pt]
\parbox{0.95\textwidth}{\footnotesize Paired comparison: the corner error decreases by $\ge$1\,mm for 79.8\% of the boxes and increases by $\ge$1\,mm for 12.2\%. GT-free metrics (all boxes): RGB edge error 0.83 \ra{} 0.50\,px, depth residual 0.19 \ra{} 0.35\,mm, silhouette IoU 0.977 \ra{} 0.976.}
\end{table*}

\begin{figure*}[!t]
\centering
\includegraphics[height=4.3cm]{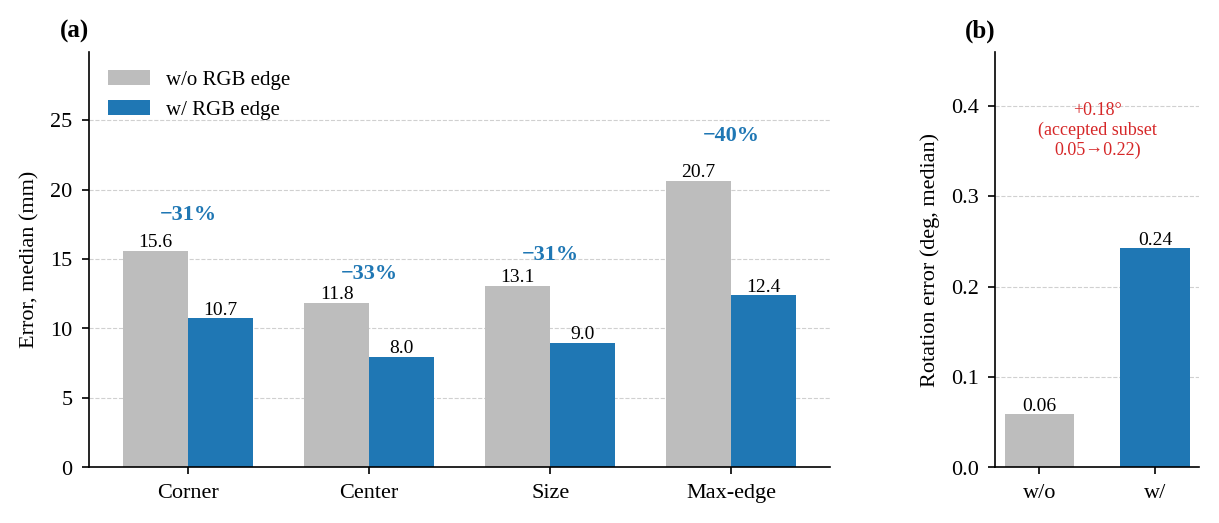}\hfil
\includegraphics[height=4.3cm]{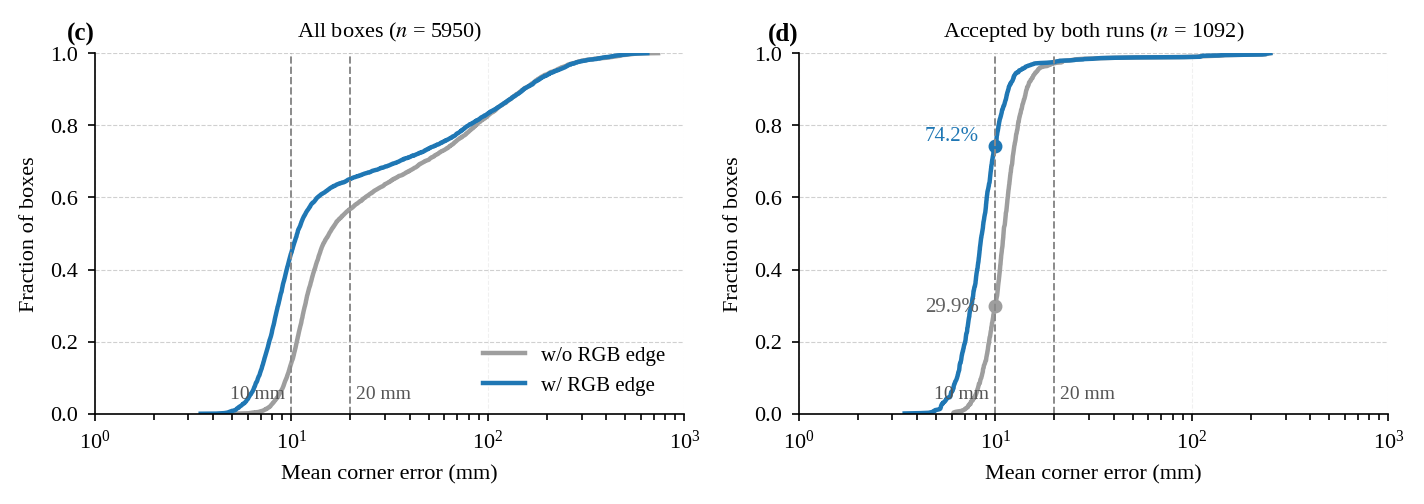}
\caption{RGB edge ablation on \dset{box\_sim}. Left: (a) median position and size errors of all boxes; (b) median rotation error, $+0.18\dg$ for all boxes ($0.05\dg$ \ra{} $0.22\dg$ on boxes accepted in both runs). Right: cumulative distribution of the corner error for (a) all boxes and (b) boxes accepted in both runs.}
\label{fig:box_abl}
\end{figure*}

\emph{Simulation:} The effect is complementary to that on bolts. The faces of a carton are large planes, so depth and silhouette already constrain its orientation to within $0.25\dg$; its dimensional boundaries (the edges), however, are smoothed in depth but sharp in RGB. The RGB edge term therefore mainly locks the lateral edges and substantially improves position and dimensions (\tabref{tab:box_abl_sim} and \figref{fig:box_abl}): over all boxes, the corner error decreases by 31\% and the max-edge error by 40\%; for the 1092 boxes accepted in both runs, the fraction with corner error below 10\mm{} rises from 29.9\% to 74.2\%. The price is a small increase of the rotation error ($0.05\dg$ \ra{} $0.22\dg$, about $0.17\dg$) and of the depth residual (0.19 \ra{} 0.35\mm), because the edge term pulls the model toward the image edges, which slightly conflicts with the smoothed depth. For a 40\,cm suction gripper, angle changes of $0.2\dg$ are negligible, whereas boundary improvements of 5--8\mm{} directly determine whether the gripper lies entirely within the top face. The overhead of the RGB edge term is small: image edges are extracted once before optimization, and only sparse visible edge points are projected and matched during the iterations. Fine fitting increases from 3.4 to 4.0\,s per frame, and the total fitting time from 8.2 to 8.4\,s per frame.

\begin{table}[!t]
\caption{Ablation of the RGB Edge Term on \dset{box\_real} (GT-Free Metrics, Medians, W/o RGB \ra{} W/ RGB)\label{tab:box_abl_real}}
\centering
\setlength{\tabcolsep}{2pt}
\begin{tabular}{lrcccc}
\toprule
Subset & $n$ & \makecell{Edge err.\\ (px)} & \makecell{Depth res.\\ (mm)} & Sil.\ IoU & \makecell{Corner diff.\\ to pseudo-\\label (mm)}\\
\midrule
All boxes & 2932 & \makecell{2.16 \ra{}\\ 0.84} & \makecell{3.78 \ra{}\\ 4.08} & \makecell{0.899 \ra{}\\ 0.903} & \makecell{26.4 \ra{}\\ 26.2}\\
\makecell[l]{Accepted\\ w/ RGB} & 279 & \makecell{2.19 \ra{}\\ 0.94} & \makecell{3.58 \ra{}\\ 3.80} & \makecell{0.941 \ra{}\\ 0.950} & --\\
\makecell[l]{Accepted in\\ both runs} & 191 & \makecell{2.11 \ra{}\\ 0.97} & \makecell{3.48 \ra{}\\ 3.63} & \makecell{0.947 \ra{}\\ 0.956} & \makecell{9.3 \ra{}\\ 5.7}\\
\bottomrule
\end{tabular}\\[3pt]
\parbox{0.95\columnwidth}{\footnotesize Paired: the edge error decreases by $>$0.3\,px for 91.1\% of the boxes and increases for 2.3\%; boxes with edge error $>$1\,px: 94.7\% \ra{} 35.4\%, $>$2\,px: 55.8\% \ra{} 8.6\%. Pseudo-labels were generated with the RGB term and are not independent ground truth.}
\end{table}

\begin{figure}[!t]
\centering
\includegraphics[width=\columnwidth]{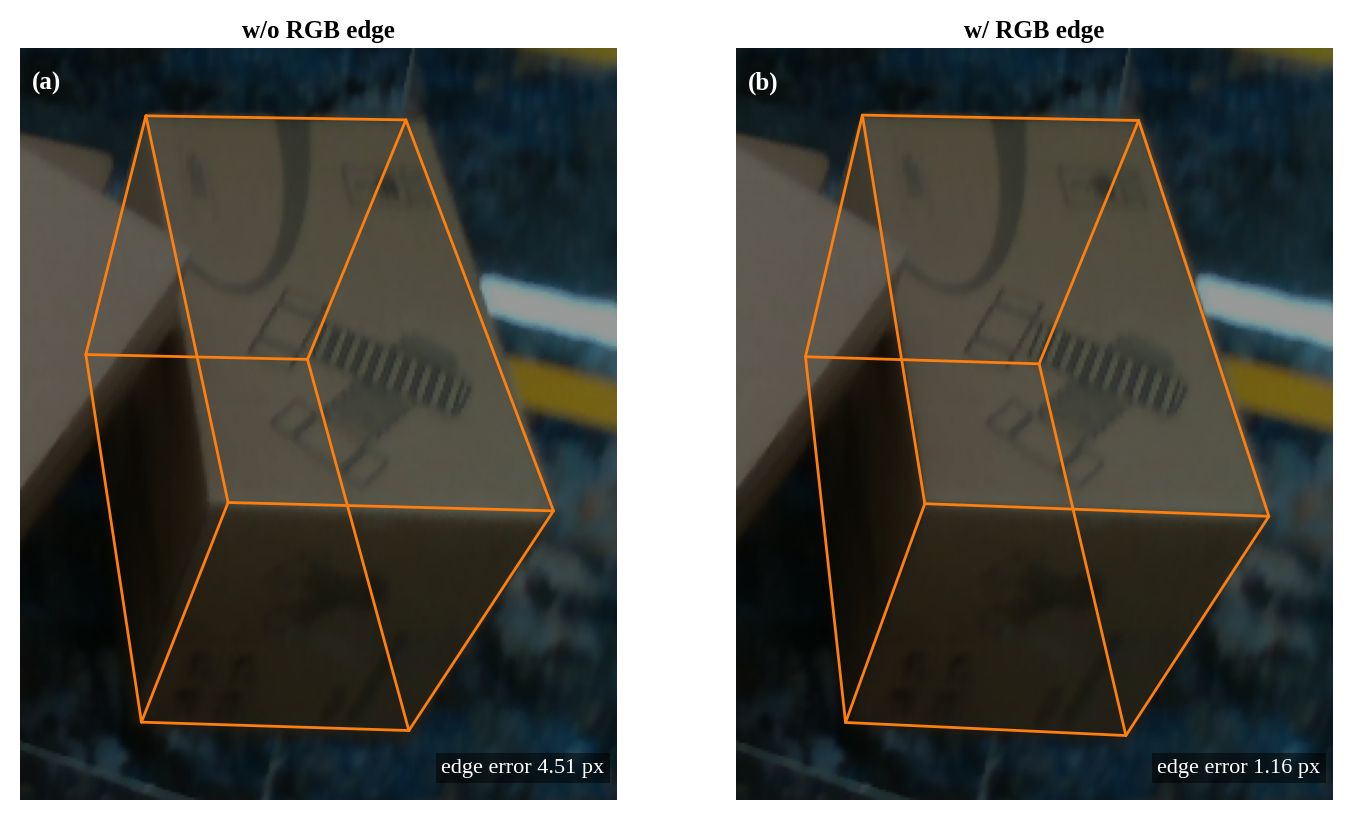}
\caption{RGB edge ablation on a real carton (\dset{box\_real}). The fitted box is projected (a) without and (b) with the RGB edge term; the median distance from the visible model edges to the image edges drops from 4.51\,px to 1.16\,px. Real cartons have no ground truth; the edge error is a GT-free metric.}
\label{fig:box_real_rgb}
\end{figure}

\emph{Real cartons:} The simulation ablation uses ideal depth. To examine real scenes, we compare $\wedg=1$ and $0$ on the same SAM masks and the same 2932 boxes of \dset{box\_real}, with all other settings identical (\tabref{tab:box_abl_real} and \figref{fig:box_real_rgb}). Without independent ground truth, the main metric is the ground-truth-free edge error, i.e., the median distance from the visible model edges to the Canny edges of the image. With the RGB term, the median edge error over all boxes drops from 2.16\,px to 0.84\,px; it decreases by more than 0.3\,px for 91.1\% of the boxes and increases for only 2.3\%, and the fraction of boxes with an edge error above 2\,px falls from 55.8\% to 8.6\%. The silhouette IoU increases slightly (0.899 \ra{} 0.903) and the depth residual increases slightly (3.78 \ra{} 4.08\mm), consistent with the observation in simulation that the edge term pulls the model toward the image edges and slightly conflicts with the smoothed depth. Real depth is smoothed at the carton edges, so depth and silhouette alone hardly determine the box boundaries, in agreement with the conclusion for bolts in \secref{sec:bolt_ablation}. Two caveats apply. First, the edge error is exactly the quantity optimized by the RGB term, so it is partly a self-evaluation. Second, the pseudo-labels were generated with the RGB term, so the difference to them is for reference only: for the 191 boxes accepted in both runs, the median corner difference drops from 9.3\mm{} to 5.7\mm{} (fraction below 10\mm: 53.4\% \ra{} 75.4\%), whereas over all boxes the two runs are almost identical (26.4 vs.\ 26.2\mm).

\subsection{Depalletizing at a Public Industrial Logistics Exhibition}\label{sec:expo}
To verify the usability of the method under realistic conditions, we deployed the system at a public industrial logistics exhibition, where a large industrial arm with a 40\,cm $\times$ 40\,cm square suction gripper continuously picked real logistics cartons filled with goods. The cartons were placed randomly, with lengths of 35--60\,cm, widths of 25--42\,cm, and heights of 25--55\,cm; the system knew none of the sizes in advance and used no training or templates for the carton types. As in bolt sorting, the system needs the full 6D pose and three dimensions of every carton to infer which cartons lie on top of which. Only cartons that pass the completeness check and are not covered by another carton are selected as targets, and the suction pose is planned from their top face.

\begin{table}[!t]
\caption{Depalletizing at a Public Industrial Logistics Exhibition\label{tab:expo}}
\centering
\begin{tabular}{p{0.3\columnwidth}p{0.58\columnwidth}}
\toprule
Item & Value\\
\midrule
Objects & Real logistics cartons filled with goods, random sizes 35--60 $\times$ 25--42 $\times$ 25--55\,cm (L $\times$ W $\times$ H)\\
End effector & 40\,cm $\times$ 40\,cm square suction gripper on a large industrial arm\\
Pick success & 99/100\\
Failure & 1: SAM merged two adjacent, similar-looking cartons into one mask\\
Perception (RTX 4060 laptop) & 4.44\,s per frame (38 logged frames, 154 boxes; 1.10\,s per box)\\
Robot cycle (suction, transfer, placement) & $\approx$31\,s\\
\bottomrule
\end{tabular}\\[3pt]
\parbox{0.95\columnwidth}{\footnotesize Per-box time = total perception time / total number of boxes (4.44\,s $\times$ 38 / 154).}
\end{table}

Of 100 picks, 99 succeeded (\tabref{tab:expo}). In the only failure, SAM segmented two adjacent, similar-looking cartons as one mask, so the fitted ``box'' spanned two real boxes and the suction position was wrong. Perception runs on an RTX 4060 laptop GPU and takes 4.44\,s per frame on average (about four boxes; 1.10\,s per box), about 14\% of the robot cycle of about 31\,s (including suction, transfer, and placement), so it can be fully hidden behind the robot motion. The size range of the exhibition cartons differs from the simulated data, with some cartons lower or higher than in simulation; because the method requires no training, a loose upper bound on the size is all it needs. 

\subsection{Computation Time}
On the offline server (four processes sharing one CPU; for relative comparison between methods only), our method takes 26.0, 12.6, 8.0, and 8.0\,s per frame on \dset{bolt\_sim}, \dset{bolt\_real}, \dset{box\_sim}, and \dset{box\_real}, respectively (0.41, 0.37, 1.84, and 1.86\,s per instance). Deployment times are those in Tables~\ref{tab:bolt_robot} and~\ref{tab:expo}. On the two robots, perception takes about 16--25\% (bolts) and 14\% (cartons) of the robot cycle and is not the bottleneck. In the current implementation, the edge correspondence search is still a Python loop that has not been optimized, leaving considerable room for speed-up.

\section{Discussion and Limitations}\label{sec:discussion}
\emph{Under-determined dimensions due to occlusion:} When one end is occluded, only a lower bound of the dimension can be estimated. The method relies on the completeness check to reject such fits, so only part of the objects is confirmed per frame (about half of the simulated bolts and 9.5\% of the side-view cartons). In closed-loop picking, rejected objects become visible after the objects above them have been removed, so the effect on throughput is limited (a graspable bolt was available in 200 of 200 cycles).

\emph{Segmentation errors:} The method takes SAM masks as input. When adjacent similar objects are merged into one mask (the only failure at the exhibition), the fit spans several objects. Because the method outputs continuous dimensions, such fits could be rejected with size priors (e.g., the maximum carton edge length) or silhouette consistency, which is a simple direction for improvement.

\emph{Appearance gap:} Industrial CAD models are mostly untextured, whereas logistics cartons carry shipping labels, barcodes, and product prints. Methods that match or align rendered appearance features~\cite{wen2024foundationpose,lin2024sam6d,mikestikova2026alignpose} must compare untextured renderings with real printed appearance and may suffer from this appearance gap. Our method uses no appearance features, only depth and geometric edges; edge correspondences require the image gradient to agree with the model line normal and are robustly weighted, so wrong correspondences caused by prints have limited influence. The real printed cartons at the exhibition (99 of 100 picks) support this to some extent; a systematic evaluation of robustness to lighting changes and surface contamination is left for future work.

\emph{Real depth bias:} Quantization and foreground dilation of real depth cause a common offset of about 1\mm{} in the bolt length, which can be estimated and corrected from the standard-length table alone, without ground truth.

\emph{Ground-truth limitations:} \dset{box\_real} has no independent ground truth and is evaluated mainly with ground-truth-free metrics. These metrics separate good and bad fits in aggregate, but their per-instance correlation with the true error is moderate (Spearman $\rho$ with MSSD in simulation: silhouette IoU $-0.50$, depth residual 0.44, edge error 0.20); whether an individual fit can be trusted must be decided by the completeness check.

\emph{Scope:} We validated the two most representative types of part families, piecewise stretching ($K=1$) and three-axis scaling ($K=3$). Nuts, washers, profiles, and similar families can be described with the same annotation and are left for future work. Families whose topology changes (e.g., different numbers of holes) are outside the scope of the method.

\emph{Speed:} The current implementation has not been optimized for speed. The FoundationPose and SAM-6D timings are earlier measurements, and we compare only their growth with the number of specifications.

\section{Conclusion}\label{sec:conclusion}
For the part families that are ubiquitous in industry, we proposed a training-free method that jointly estimates the pose and continuous dimensions with a single parametric CAD. With one CAD and a few lines of dimension annotation, depth--SDF, silhouette, and RGB edge residuals determine the 6D pose and the dimensions in a single Levenberg--Marquardt optimization whose cost is independent of the number of specifications, and a ground-truth-free completeness check ensures that accepted dimension estimates are reliable. Simulated and real experiments on bolts and cartons and two closed-loop robot systems show that the method matches the accuracy of one CAD per specification in multi-specification identification at a much lower cost, clearly outperforms the direct use of existing foundation-model-based methods, and handles cartons of unknown continuous size for which no CAD library can be built. Future work includes extending the method to more parametric families, detecting segmentation errors with size priors, and accelerating the implementation for production cycle times.

\section*{Supplementary Material}
The supplementary material (to be released with the code) contains videos of bolt sorting and of depalletizing at the exhibition, the full length-classification and per-specification query results, a comparison of simulated and real RGB images, an analysis of the reliability of the ground-truth-free metrics, the fitting time versus the number of masks, the box ablation grouped by distance (improvements in all four ranges between 0.68 and 3.30\,m), the differences between real-box fits and pseudo-labels, and the confusion matrices without the completeness check.

\section*{Data and Code Availability}
The four datasets (\dset{bolt\_sim}, \dset{bolt\_real}, \dset{box\_sim}, and \dset{box\_real}, including SAM masks and the pose and size annotations generated by our method), the code, and one-command reproduction scripts will be released publicly. 



\end{document}